\documentclass{article}
\usepackage{iclr2027_conference,times}
\iclrfinalcopy

\newif\ifpreprint
\preprintfalse
\ifpreprint\iclrfinalcopy\fi

\usepackage{amsmath,amsfonts,bm}

\def\eqref#1{equation~\ref{#1}}

\def\1{\bm{1}}

\DeclareMathAlphabet{\mathsfit}{\encodingdefault}{\sfdefault}{m}{sl}
\SetMathAlphabet{\mathsfit}{bold}{\encodingdefault}{\sfdefault}{bx}{n}

\newcommand{\R}{\mathbb{R}}

\DeclareMathOperator*{\argmin}{arg\,min}

\usepackage[T1]{fontenc}
\usepackage{microtype}
\usepackage{hyperref}
\usepackage{url}
\usepackage{booktabs}
\usepackage{makecell}
\usepackage{multirow}
\usepackage{siunitx}
\usepackage{cleveref}
\usepackage{float}
\usepackage{placeins}
\usepackage{adjustbox}
\usepackage{graphicx}
\usepackage{mathtools}
\usepackage{amsmath,amssymb}
\usepackage{dsfont}
\usepackage{wrapfig}
\usepackage{subcaption}
\usepackage{csquotes}
\usepackage[inline]{enumitem}
\usepackage[dvipsnames]{xcolor}

\usepackage{tcolorbox}
\newtcolorbox{llmprompt}[1]{%
  colback=blue!5, colframe=blue!30, boxrule=1.5pt, width=\textwidth, 
  title=\vspace{3pt}#1, fonttitle=\bfseries,
  arc=2mm,
  fontupper=\small
}

\newcommand{\linkCode}[0]{\href{https://github.com/felixdivo/zeitgeist}{github.com/felixdivo/zeitgeist}}
\newcommand{\linkCheckpoints}[0]{\href{https://huggingface.co/felixdivo/zeitgeist}{Hugging~Face}}

\newcommand{\densePar}[1]{\textbf{#1}\hspace{0.5ex}}

\definecolor{figBlue}{RGB}{65,90,119}
\definecolor{figGold}{RGB}{212,160,55}
\definecolor{figGreen}{RGB}{42,122,55}
\definecolor{figRed}{RGB}{164,49,49}

\newcommand{\indicator}[0]{\mathds{1}}

\title{
Finding the Zeitgeist\\in Time Series Foundation Models}

\newcommand{\sepAuthor}[0]{\hspace{1.6em}}
\newcommand{\sepAffil}[0]{\hspace{1.2em}}
\newcommand{\affil}[1]{\textsuperscript{\mdseries #1}}
\newcommand{\authorBlock}[0]{%
    \begin{minipage}[t]{\dimexpr\textwidth-2\tabcolsep\relax}
    Felix Divo\affil{1*} \sepAuthor{}
    Paul Rabich\affil{1*} \sepAuthor{}
    Maurice Kraus\affil{1*} \sepAuthor{}
    Ruben Härle\affil{1} \\[0.3ex]
    Simon Kohaut\affil{1} \sepAuthor{}
    Patrick Ahrend \sepAuthor{}
    Devendra S. Dhami\affil{2} \sepAuthor{}
    Kristian Kersting\affil{1,3,4,5}
    \par\vspace{1.2ex}
    \mdseries\small
    \affil{1}AI \& ML Group, TU Darmstadt \sepAffil{}
    \affil{2}TU Eindhoven \sepAffil{}
    \affil{3}hessian.AI \\
    \affil{4}German Research Center for AI (DFKI) \sepAffil{}
    \affil{5}Centre for Cognitive Science, TU Darmstadt
    \end{minipage}%
}
\newcommand{\equalContribFootnote}[0]{%
    \begingroup
    \renewcommand{\thefootnote}{\fnsymbol{footnote}}%
    \footnotetext[1]{Equal contribution. Correspondence to \href{mailto:felix.divo@tu-darmstadt.de}{\texttt{felix.divo@tu-darmstadt.de}}.}%
    \endgroup
}
\author{\authorBlock{}\vspace{-\baselineskip}}

\Crefname{section}{Sec.}{Secs.}
\Crefname{subsection}{Sec.}{Secs.}
\Crefname{subsubsection}{Sec.}{Secs.}
\Crefname{figure}{Fig.}{Figs.}
\Crefname{table}{Tab.}{Tabs.}
\Crefname{equation}{Eq.}{Eqs.}
\Crefname{appendix}{App.}{Apps.}

\begin{document}

\maketitle
\ifpreprint\lhead{Preprint}\fi
\ificlrfinal\equalContribFootnote{}\fi

\begin{abstract}
Time series foundation models~(TSFMs) achieve strong zero-shot and transfer performance across diverse tasks, yet their internal representations remain poorly understood.
Although sparse autoencoders~(SAEs) have emerged as a powerful tool for mechanistic interpretability in language and vision models, this has not yet been established with TSFMs.
We conduct the first large-scale exploration of their internal representations using SAEs, uncovering sparse features that align with interpretable temporal patterns.
Moving beyond only probing for hypothesized concepts, SAEs cast opaque model internals into disentangled, often monosemantic features.
To structure their large latent space, we establish \emph{Zeitgeist}, an unsupervised method for fully automated characterization of individual latent features.
Zeitgeist enables creating a characterizing atlas of activating geometries, captions, frequency, locality, and positional affinity, describing the inner workings of TSFMs.
We demonstrate Zeitgeist's generality across 9 TSFMs, spanning 3 architectural families, and provide new insights into their systematic differences in representation structure.
Moreover, we show that Zeitgeist's internal representations are not only a tool for interpretability but can also be leveraged for targeted interventions on a TSFM's activations, providing a strong foundation for steering downstream applications.
\end{abstract}

\begin{figure}[h]
    \centering
    \includegraphics[width=0.98\linewidth]{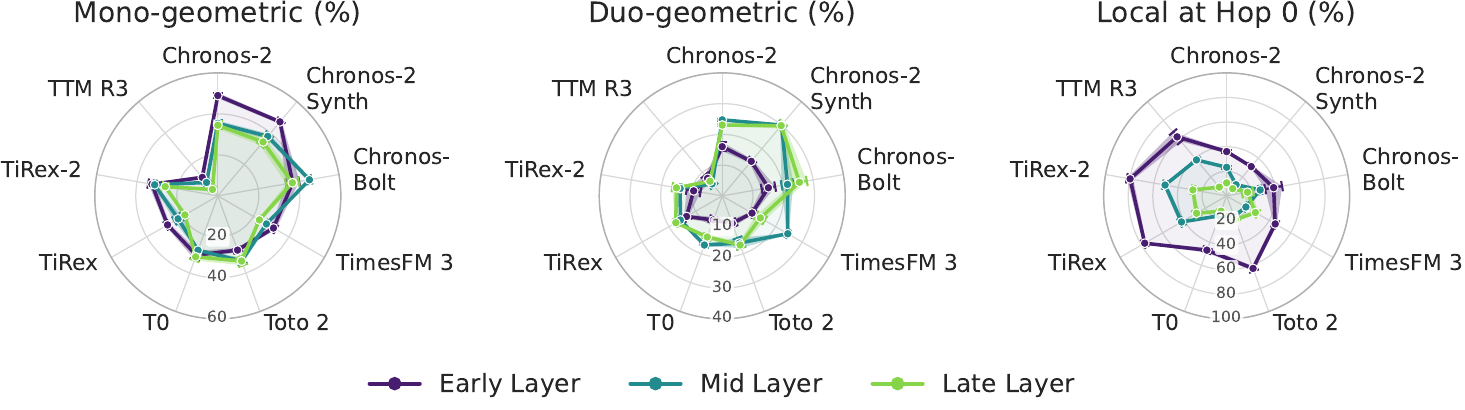}
    \caption{\textbf{Zeitgeist unveiling interpretable characteristics, by model and layer depth:}
    Using Zeitgeist, one obtains an explanatory set of properties of the latent features of an SAE fitted on a TSFM, such as geometricity and locality, that enable scalable introspection and downstream steering.
    Results are aggregated over three seeds.
    The shading and whiskers indicate one standard deviation.}
    \label{fig:tsfm_model_overview}
\end{figure}

\FloatBarrier

\section{Introduction}
\label{sec:intro}

Time series foundation models~(TSFMs) have recently emerged as a powerful new paradigm for forecasting and representation learning across diverse temporal domains.
By adapting architectures originally developed for language and vision data to the specific challenges of time series modeling~\citep{ansari2024chronos,ansari2025chronos2,Moirai20,auer:25tirex,DasKSZ24_TimesFM}, forecasting TSFMs have since become standard in the repertoire of many modern time series practitioners.

More specifically, they are considered \emph{foundational} because they are trained to simultaneously model a wide variety of numerical time series using a single set of weights.
As a result, TSFMs achieve strong zero-shot transfer performance across many forecasting tasks~\citep{aksu2024gifteval,shchur2026fevbench}.
At present, however, the internal representations of TSFMs and how they support forecasting behavior remain poorly understood and are an active area of research~(see \Cref{sec:related_work}).

While linear probing has since been used to peek into TSFMs~\citep{pandey2025internal,wilinski2025exploring,chemeris2026aionoscope,zhouEidosLatentSpacePredictive2026}, it is fundamentally limited by the diversity and completeness of the probing labels.
In other words, one already needs to a priori know what to look for in order to identify it in the model.
In contrast, mechanistic interpretability~(mech interp) has made substantial progress in Large Language Models~(LLMs), driven by extracting hidden activations and subsequent self-supervised learning of dictionaries of their representation using sparse autoencoders (SAEs)~\citep{cunningham2024sparse, bricken2023towards, stevens2025interpretabletestablevisionfeatures}.
These SAEs act as lenses into the otherwise opaque inner processes of these overwhelmingly large foundation models, without requiring comprehensive a priori hypotheses of the concepts contained therein.
They have proven themselves as a particularly effective tool for discovering disentangled, often monosemantic features~\citep{harle2025monosemanticity} that humans can inspect.
Their success has since sparked further progress by moving beyond deciphering individual features and neurons to circuits~\citep{dunefsky2024transcoders} and to multimodal models~\citep{shen2026vlsae,pach2025sparse}.

These approaches have shown that seemingly complex behaviors can often be explained by relatively simple, reusable components embedded in high-dimensional residual streams, even without specifying target concepts in advance.
Since modern TSFMs closely mirror LLMs in both architecture and training dynamics, a natural question arises:
Do similar interpretable features exist within TSFMs, and can the same methods be applied to lead to the same level of success?
This work shows how such a transfer is possible with a diverse set of both SAE and foundation model architectures.
Hereby, we move substantially beyond the initial soundings of \citet{mishra2026dissecting}, which considered only a single SAE type and only the time-step-wise Chronos-1, without the goal of comparing across models and a comprehensive feature analysis.
While early work investigated dictionary learning on classical per-domain models~\citep{kalnare2025mechanistic,yildirim2026superposition}, we argue that SAEs are particularly well-suited for foundation models due to the extremely diverse nature of their training data, rendering hypothesis-driven probing insufficient for obtaining an exhaustive description of the model.

Once trained, a major challenge with SAEs is their complexity due to their vast size, which has limited prior attempts to use them for time series models~\citep{kalnare2025mechanistic,mishra2026dissecting,yildirim2026superposition}.
To aid human interpretability, our proposed method \emph{Zeitgeist} structures the SAE latent space along five complementary axes, such as geometricity and locality, yielding insights into a TSFM's internal representations~(see \Cref{fig:tsfm_model_overview}).
Namely, we combine SAEs with an automated interpretability~(auto-interp) pipeline that measures the individual features' activating geometries, textual captions, frequency, locality, and positional affinity.
This allows for building an atlas that describes the otherwise unwieldy hidden representations of TSFMs using human-interpretable features.
Ultimately, this unlocks new applications, of which we demonstrate steering using interventions on latent activations.

\densePar{Contributions.}
\vspace{-0.5\baselineskip}
\begin{enumerate}[label=\textbf{\roman*)}]
    \item We provide, to the best of our knowledge, the first comprehensive adaptation of SAEs to TSFMs, learning sparse and interpretable features, comparing three widely used dictionary learning architectures on 9 foundation models across TSFM architectures.
    \item This enables unsupervised and extensive exploration of TSFM internals, whereas existing probing methods relied on a predefined and limiting set of hypothesis features.
    \item We propose \emph{Zeitgeist}\footnote{Code available at \linkCode{}.
    Example checkpoints and atlases available at \linkCheckpoints{}.}, an automatic interpretability method to characterize SAE latents by five dimensions tailored to time series.
    It works across datasets, models, layers, and configurations.
    \item We show how Zeitgeist yields atlases that render thousands of latent features systematically explorable and comparable across multiple SAEs and model families.
    To our knowledge, this is the first large-scale systematic characterization of SAE feature spaces in TSFMs.
    \item We show that atlas features act as steering directions, outperforming alternative interventions in recovering known effects.
\end{enumerate}

\section{Related Work}
\label{sec:related_work}

\densePar{Interpreting Temporal Representations.}
Probing studies examine which predefined temporal concepts are accessible in TSFM hidden states and how their encoding varies across layers~\citep{pandey2025internal,chemeris2026aionoscope}.
Such probes test the recoverability of specified properties, rather than enumerating the features learned by the model.
Beyond time series, \citet{odonnat2026probing} show that probing outcomes depend jointly on layer depth and on the module within a Transformer block, with intermediate representations often outperforming the final residual stream.
\citet{wilinski2025exploring} and \citet{zhouEidosLatentSpacePredictive2026} additionally connect representation analysis to concept-informed steering.
Complementary work studies rank structure and component redundancy~\citep{yu2026rank,baoUniversalRedundanciesTime2026}, relates forecasting hallucinations to hidden-state signal subspaces~\citep{zouinvestigating}, or tests forecast responses to controlled temporal interventions~\citep{jander2026causal}.
For task-specific models, RioT~\citep{kraus2025right} uses feedback on explanations to discourage reliance on spurious correlations~\citep{steinmann2024navigating}.
Zeitgeist complements these targeted analyses by learning features without temporal concept labels and characterizing their activating patterns afterward.

\densePar{Sparse Autoencoders for Mechanistic Interpretability.}
SAEs decompose hidden states into sparse combinations of learned directions, enabling feature discovery beyond individual neurons~\citep{bricken2023towards,cunningham2024sparse}, which can encode multiple features in superposition~\citep{elhage2022toy}.
This approach has scaled well to LLMs~\citep{templeton2024scaling,gao2024scaling}.
However, because large dictionaries are impractical to inspect manually, automated interpretation generates natural-language feature explanations at scale~\citep{paulo2025automatically}.
Structured variants organize features hierarchically with Matryoshka SAEs~\citep{bussmann2025matryoshka} or encourage consistency across neighboring representations with Temporal SAEs~\citep{bhalla2026temporalsae}.
These methods provide the SAEs and automated-interpretation foundations for Zeitgeist.

\densePar{Sparse Features in Time Series Models.}
In dynamical systems, autoencoders have been used to learn sparse and interpretable latent coordinates of temporal data~\citep{luschDeepLearningUniversal2018,championDatadrivenDiscoveryCoordinates2019}.
For time series classification, \citet{kalnare2025mechanistic} combine SAEs with activation patching.
In forecasting with PatchTST, \citet{yildirim2026superposition} find a limited impact from dictionary expansion and latent interventions, cautioning against assuming a strong superposition in all temporal models.
\citet{oublal2026timesae} explain black-box time-series models via sparse representations without access to hidden states.
Closest to our work, \citet{mishra2026dissecting} trains TopK SAEs on Chronos-T5-Large, links features to synthetic temporal patterns, and tests them via ablations, while \citet{lakhanpal2026timesae} apply SAEs to MOMENT~\citep{goswami2024moment} and study latent steering.
Extending these single-model studies, Zeitgeist enables automated analysis across TSFMs and SAE variants, combining activation geometry, frequency, locality, positional affinity, and captions into an explorable, comparable atlas.

\begin{figure}[t]
    \centering
    \includegraphics[width=\linewidth]{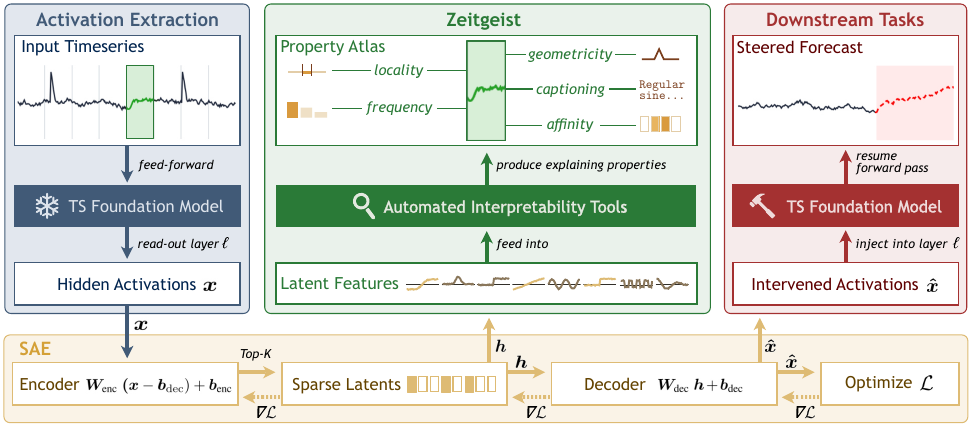}
    \caption{\textbf{Zeitgeist provides an unsupervised lens into TSFM hidden states:}
        We extract the \textcolor{figBlue}{residual-stream activations~$\bm x$} after block~$\ell$ of a frozen TSFM and train an \textcolor{figGold}{SAE} to obtain a sparse set of latent features.
        We make the obtained human-interpretable features explorable via an \textcolor{figGreen}{atlas of geometricity, locality, frequency, position affinity, and captions}, thereby unlocking downstream applications such as \textcolor{figRed}{steered forecasting} that is grounded in a model's observed reasoning patterns.
    }
    \label{fig:main}
\end{figure}

\section{Zeitgeist}
\label{sec:crystal-meth}

To peek into TSFMs, Zeitgeist first extracts activations from their hidden layers~(\Cref{sec:meth:extracting}) and employs SAEs as a lens into them~(\Cref{sec:meth:sae}).
Thereafter, we show how the SAE's latent space can be mapped out for effective exploration~(\Cref{sec:meth:feature_analysis}).
Finally, we show how Zeitgeist's latent features can be leveraged in downstream applications~(\Cref{sec:meth:downstream_applications}).
\Cref{fig:main} provides a complete overview of Zeitgeist.

\subsection{Extracting Hidden States from TSFMs}
\label{sec:meth:extracting}

We now describe how hidden states $\bm x$ are obtained.
Consider a pretrained TSFM operating on patchified time series inputs of length $T$.
Given a time series window $\bm s \in \mathcal{S} \subseteq \mathbb{R}^{T}$, we partition it into $P$ non-overlapping patches of length $L$ such that $T = P \cdot L$.
After patch embedding, the sequence of patch tokens is processed by multiple blocks.
At layer $\ell$, the model produces a sequence of residual stream hidden states $\bm X^{(\ell)}(\bm s) = (\bm x^{(\ell)}_1(\bm s), \dots, \bm x^{(\ell)}_P(\bm s))$ with $\bm x^{(\ell)}_p(\bm s) \in \mathbb{R}^{d_{\mathrm{model}}}$.
Each vector $\bm x^{(\ell)}_p(\bm s)$ represents the model's internal encoding of a temporal patch at position $p$.

For SAE training, we treat individual hidden states as independent samples and construct a dataset $\mathcal{D}^{(\ell)} = \{\bm x^{(\ell)}_p(\bm s) \}_{\bm s \in \mathcal{S}, p \in \{1,\dots,P\}}$ aggregated across time series, windows, and patch positions.
Note that neighboring patches are not truly independent, yet treating them separately allows decoding and interpreting each token's specific representation~\citep{bricken2023towards}.
We exclude any special tokens from the dataset, as is common in SAE training~\citep{bloom2024saelens}.

\subsection{Sparse Autoencoders for Temporal Dictionary Learning}
\label{sec:meth:sae}

We use established sparse autoencoder (SAE) architectures to decompose hidden states $\bm{x}\in\mathbb{R}^{d_{\mathrm{model}}}$ of a frozen TSFM into sparse features.
An encoder $E$ and sparsifying nonlinearity $\sigma$ produce an overcomplete code $\bm{h}\in\mathbb{R}^{d_{\mathrm{sae}}}$, from which a linear decoder reconstructs the hidden state:
\begin{equation}
    \bm{h} = \sigma(E(\bm{x})), \qquad
    \hat{\bm{x}} = D(\bm{h})
    = \bm{W}_{\mathrm{dec}}\bm{h}+\bm{b}_{\mathrm{dec}}\;.
\end{equation}
The decoder columns form a learned dictionary.
Importantly, training uses no temporal concept labels or other supervised guidance.
All variants use BatchTopK sparsity~\citep{bussmannBatchTopKSparseAutoencoders2024}, which shares an activation budget across a batch.
Matryoshka SAEs~\citep{bussmann2025matryoshka} additionally require nested dictionary prefixes to reconstruct the input.
Our default, the Temporal SAE (T-SAE; \citealp{bhalla2026temporalsae}), combines nested reconstruction with a contrastive loss encouraging similar high-level codes for consecutive patches within the same time-series window.
BatchTopK and Matryoshka serve as ablations without this temporal loss.
Full formulations and training objectives are provided in \Cref{app:sec:meth:sae}.
The learned features are characterized after training to form the atlas in \Cref{sec:meth:feature_analysis}.

\subsection{Mapping out the Latent Space}
\label{sec:meth:feature_analysis}

The learned dictionary provides latent features, but does not by itself explain which temporal patterns they represent.
We build an inspectable \emph{atlas} by relating feature activations to their inputs on an in-domain probing corpus.
A firing index records firing counts and sampled activating series and hidden activations, supporting the measurement of the following five complementary feature characteristics.

\densePar{Frequency.}
The firing rate measures how widely a feature is used across the probing corpus.
For $N$ probed patches, we compute $\rho_j = \frac{1}{N}\sum_{n=1}^{N}\indicator\!\left[h_{n,j}>0\right]$, where $h_{n,j}$ is the SAE activation of feature $j$ on patch $n$.
We restrict subsequent analyses to more common features with $\rho_j\geq10^{-6}$.

\densePar{Positional Affinity.}
Features may favor particular context positions, such as the beginning or end of a window.
We average each feature's activation magnitude at each position across its indexed firing series, then normalize the profile to sum to one.
The resulting distribution describes where activation is concentrated, separately from how frequently the feature fires overall, as shown in \Cref{app:sec:res:positional_affinity}.

\densePar{Locality.}
A feature's activation can reflect both the current patch and its surrounding context.
To assess this dependence, we fix an activating patch and its $r$ neighboring patches on each side, perturb the remaining context, and rerun the TSFM and SAE.
Across activating examples, we record whether the feature remains active at that position.
A feature is \emph{hop-$r$ local} when a one-sided exact binomial test supports an activation-survival probability above $0.9$ at significance level $0.05$.
We deliberately set the bar for locality rather high to minimize wrong conclusions from global features erroneously labeled as local.
We report the smallest radius that passes; hop-0 retains only the activating patch.
We correct the perturbed region to preserve whole-series mean and variance, controlling changes induced by input normalization.
Locality is relative to the chosen perturbations.
See \Cref{sec:app:meth:locality} for details.

\densePar{Geometricity.}
A feature's activating patches need not share a single shape.
We therefore cluster input patches within each feature to identify recurring geometries before assigning a textual description.
This distinguishes features associated with one dominant shape from those associated with several different shapes.
From each selected firing series, we extract the maximally activating patch, preventing repeated firings within one series from dominating the sample.
We standardize each patch to compare shape rather than absolute level or amplitude.
We then apply average-linkage hierarchical clustering, cutting the dendrogram at 80\% of its maximum merge distance.
The distance between two patches is the minimum Euclidean distance over relative shifts of -1, 0 and +1 time steps, computed on the overlapping samples and rescaled for the overlap length.
This groups visually similar shapes despite small temporal offsets, without allowing arbitrary warping of the time axis as in DTW~\citep{vintsyukSpeechDiscriminationDynamic1972,itakura1975minimum, sakoe1978dynamic}.
Clusters containing less than 5\% of sampled patches are pooled into a residual group rather than treated as separate recurring shapes.
A feature is \emph{mono-geometric} if its largest retained cluster accounts for at least 70\% of all sampled patches, \emph{duo-geometric} if the two largest jointly reach 70\% but neither does alone, and \emph{poly-geometric} otherwise.
These categories summarize the concentration of activating shapes, while the retained clusters supply representative examples for captioning.

\densePar{Captioning.}
We turn the clustered shapes into readable descriptions in two stages.
First, an LLM captions each retained shape cluster from its \emph{medoid}, the member patch with the smallest total within-cluster distance, using a few-shot prompt.
Unlike an average trace, the medoid is an observed example and does not blur slightly shifted patterns.
Second, a feature-level prompt combines the cluster captions and their shares into a title and grouped descriptions, merging similar patterns while preserving distinct ones.
The residual group is not captioned.
The prompts and details are in \Cref{app:sec:captioning_prompts}.

\subsection{Downstream Applications: From Inspection to Intervention}
\label{sec:meth:downstream_applications}

Beyond describing a model's internal representations, the atlas provides an interface for investigating their role in forecasting.
We use selected SAE features as intervention directions and examine how the forecast changes when these directions are added to the hidden state.
This connects inspection of activating patterns to intervention in the frozen model.

For a sparse latent offset $\delta\bm h$, we decode a hidden-state direction and add it with a factor $\alpha$, which decides the strength of the intervention on the hidden states at selected context positions $\mathcal P$:
\begin{equation}
\label{eq:steering_additive_edit}
    \bm x'_p = \bm x_p+\alpha\bm d 
    \qquad\text{with}\qquad 
    p\in\mathcal P 
    \qquad\text{and}\qquad 
    \bm d = D(\delta\bm h)-D(\bm 0) = \bm W_{\mathrm{dec}}\delta\bm h\;.
\end{equation}
The edit is applied at the output of the TSFM block associated with the SAE before resuming the remaining model computation.
It retains the original hidden state and its reconstruction residual, while leaving other states unchanged at this layer.
Structural and future-patch tokens are excluded from $\mathcal P$.
Neither the observed inputs nor the model parameters are modified.
In \Cref{sec:results:targeted_steering}, paired examples determine the latent offsets, and validation data select their support and strength.

\section{Experiments}
\label{sec:exp}

Having established Zeitgeist as a pipeline from hidden states to an atlas of interventable features, we now put each stage to the test.
Our experiments answer the following questions:
\begin{itemize}[topsep=0pt]
    \item[(Q1)] Is unsupervised representation extraction with SAEs a viable lens into TSFMs?
        How does layer depth affect representations?
    \item[(Q2)] How do SAE architectures, training corpora, and hyperparameters affect extracted features?
    \item[(Q3)] What can we learn about the otherwise opaque inner workings of TSFMs and differences across architectures?
    \item[(Q4)] What do representations uncovered by Zeitgeist look like for typical time series?
    \item[(Q5)] Can the identified features be used for targeted steering of foundation model forecasts?
\end{itemize}

\densePar{Evaluated TSFMs.}
We study encoder-only Transformers (Chronos-2 and Chronos-2-Synth~\citep{ansari2025chronos2}, Chronos-Bolt~\citep{ansari2024chronos}), decoder-only Transformers (TimesFM-3.0~\citep{DasKSZ24_TimesFM}, Toto-2.0~\citep{khwaja2026toto2}, T0~\citep{meyer2026t0timeseriesfoundationmodel}), recurrent/hybrid models (TiRex~\citep{auer:25tirex}, TiRex-2~\citep{podest2026tirex2}), and an MLP-Mixer (TTM-R3~\citep{laglil2026foundationmodelsfinetuningnew}).
See \Cref{tab:tsfm_overview} in \Cref{app:sec:exp_details} for details.
All TSFMs were kept frozen throughout.
\densePar{Training and Probing Data.}
This work focuses on univariate time series; therefore, we first drew data from the diverse, large-scale KernelSynth~\citep{ansari2024chronos}, which consists of 1M univariate time series of length 1024 with no missing values.
Additionally, we source data from the GIFT-Eval~\citep{aksu2024gifteval} pretrain corpus.
Specifically, we take the first 5,000 time series, possibly containing missing values, from each constituent dataset, truncated to the last 1024 time steps each.
Together, this amounts to 88.9M tokens from 1.4M series.
\densePar{Synthetic Shapes Dataset.}
To assess whether at least some suspected key temporal structures are encoded in the hidden representations, we construct a controlled probing dataset with 14 synthetic temporal concepts.
See \Cref{app:sec:synthetic_shapes_dataset} for details.
\densePar{Sparse Autoencoders.}
We provide extensive experiments on varying hyperparameters in \Cref{sec:exp:recipes,app:sec:res:hps}.
\densePar{Captioning and Summarization LLM.}
We use \texttt{gpt-5.6-luna} at \texttt{medium} effort.
\Cref{app:sec:human_study} reports humans' assessment of the textual descriptions from Zeitgeist.
\densePar{Quantitative Comparison to Baselines.}
\Cref{app:sec:comparing_to_mishra} directly compares Zeitgeist to \citet{mishra2026dissecting}.
\densePar{Common Reference Baseline.}
As a baseline throughout, we selected T-SAE, trained for 100k steps on the KernelSynth and the GIFT-Eval pretraining subset, with expansion factor $4\times$, $k=4$, $\tau=0.05$, and $\lambda_\mathrm{temp}=0.05$.
This is discussed in depth in \Cref{sec:exp:recipes}.
We measure reconstruction quality by the fraction of variance unexplained,
$\mathrm{FVU} = \sum_i \lVert \bm{x}_i - \hat{\bm{x}}_i \rVert_2^2 \,/\, \sum_i \lVert \bm{x}_i - \bar{\bm{x}} \rVert_2^2$,
pooled over ${\sim}1$M hidden states sampled from the SAE training corpus with per-dimension mean $\bar{\bm{x}}$,
which normalizes the MSE by the error of always predicting the mean activation~\citep{gao2024scaling}.
The full experimental details are in \Cref{app:sec:exp_details}.\looseness=-1

\begin{table}[t]
    \centering
    \caption{\textbf{SAEs extract known temporal concepts.}
        The best self-supervised method per layer is highlighted in \textbf{bold}.
        Aggregated over three seeds.}
    \label{tab:synth_concept_recovery}
    \begin{tabular}{lcccc}
        \toprule
        \multirow[b]{2}{*}{\makecell{Chronos-2\\Layer of 12}} & \multicolumn{4}{c}{Geometric Mean F1 (\textuparrow{})} \\
        \cmidrule(lr){2-5}
         & Superv. LP & T-SAE & BatchTopK & Matryoshka \\
        \midrule
        3\phantom{0} (early) & 0.999 & \textbf{0.797} {\scriptsize$\pm$0.048} & 0.754 {\scriptsize$\pm$0.027} & 0.653 {\scriptsize$\pm$0.011} \\
        7\phantom{0} (mid)   & 1.000 & 0.760 {\scriptsize$\pm$0.036} & \textbf{0.795} {\scriptsize$\pm$0.029} & 0.747 {\scriptsize$\pm$0.022} \\
        11 (late)            & 1.000 & 0.640 {\scriptsize$\pm$0.024} & \textbf{0.685} {\scriptsize$\pm$0.015} & 0.655 {\scriptsize$\pm$0.025} \\
        \midrule
        Mean                 & 0.999 & 0.728 {\scriptsize$\pm$0.012} & \textbf{0.743} {\scriptsize$\pm$0.014} & 0.683 {\scriptsize$\pm$0.004} \\
        \bottomrule
    \end{tabular}
\end{table}

\subsection{Training SAEs as Lenses into TSFMs~(Q1)}

Before applying SAEs, we first verify that intermediate hidden states of \textsc{Chronos-2} encode meaningful temporal structure.
Following prior TSFM interpretability work~\citep{pandey2025internal,wilinski2025exploring,chemeris2026aionoscope}, we train linear probes directly from frozen hidden states of Chronos-2.
Specifically, we fit logistic regression classifiers supervised with labels of synthetic temporal concepts~(see \Cref{app:sec:synthetic_shapes_dataset}).
\Cref{tab:synth_concept_recovery} summarizes the performance of the supervised linear probes across all evaluated temporal concepts and compares it with the three SAE architectures.
These follow self-supervised training, and the best-matching features are selected afterward.
Overall, this demonstrates that the selected layers contain temporal concepts that can be extracted with self-supervised SAEs, providing a meaningful substrate for further representational analysis.
More detailed per-concept results for T-SAE across layers are reported in \Cref{app:sec:res:finding_known_shapes}.
Learning sparse, interpretable representations for continuous, complex time series entails some approximation error.
\Cref{tab:forecasting_quality_change} quantifies this effect by assessing forecasting performance change on the univariate GIFT-Eval test set, showing that later layers are less affected by SAE sparsity, possibly due to less error compounding.

\subsection{Effects of Differing Training Recipes~(Q2)}
\label{sec:exp:recipes}

Throughout this work, we seek combinations of data corpora, SAE architectures, and their configurations that appropriately reflect the TSFMs' internals.
Furthermore, to aid human interpretability, we select by high fractions of local and mono-/duo-geometric features and smaller latent spaces.
This section discusses tradeoffs encountered when training SAEs on TSFMs in practice.

\newcommand{\sweeprow}[3]{%
    \begin{minipage}[c]{0.04\linewidth}
        (#1)
    \end{minipage}%
    \begin{minipage}[c]{0.95\linewidth}
        \centering
        \includegraphics[width=\linewidth, trim=0 0.55cm 0 0, clip]{#2}%
        \phantomsubcaption\label{#3}%
    \end{minipage}\par\medskip
}
\begin{figure}[t]
    \centering
    \sweeprow{a}{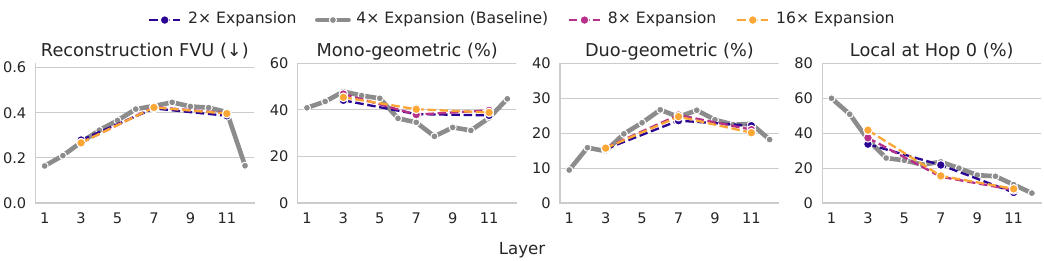}{fig:sweeps_main:expansion_factor}
    \sweeprow{b}{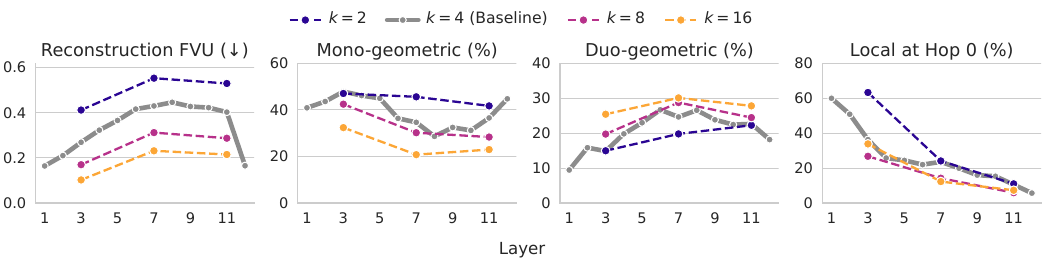}{fig:sweeps_main:k}
    \caption{\textbf{Overview of SAE hyperparameter influences across layers of Chronos-2} (horizontal axis).
        \textbf{(a)} The expansion factor has a limited effect on the learned representations.
        \textbf{(b)} The sparsity parameter $k$ strongly influences the discovered features, trading off FVU against ease of interpretability.}
    \label{fig:sweeps_main}
\end{figure}

\begin{table}[t]
    \centering
    \caption{\textbf{Effect of the training and probing corpus.}
        The results are for KernelSynth combined with GIFT-Eval, with the parentheses showing changes relative to KernelSynth alone.}
    \label{tab:data-mix-comparison}
    \begin{tabular}{lcccc}
        \toprule
        Chronos-2 Layer & FVU (\textdownarrow{}) & Mono (\%) & Duo (\%) & Locality (\%) \\
        \midrule
        3\phantom{0} (early) & 0.256 \textcolor{gray}{($+$0.013)} & 44.6 \textcolor{gray}{($+$3.2)} & 12.4 \textcolor{gray}{($+$2.5)} & 40.0 \textcolor{gray}{($-$3.7)} \\
        7\phantom{0} (mid)   & 0.410 \textcolor{gray}{($+$0.020)} & 32.6 \textcolor{gray}{($+$2.0)} & 19.3 \textcolor{gray}{($+$5.3)} & 24.8 \textcolor{gray}{($-$1.2)} \\
        11 (late)            & 0.424 \textcolor{gray}{($-$0.022)} & 32.0 \textcolor{gray}{($+$4.5)} & 14.9 \textcolor{gray}{($+$7.7)} & \phantom{0}8.8 \textcolor{gray}{($+$1.7)} \\
        \bottomrule
    \end{tabular}
\end{table}

\begin{table}[t]
    \centering
    \caption{\textbf{Quantifying the cost of sparsification.}
        Aggregated over three seeds.
        Per-domain results are found in \Cref{app:sec:res:forecast_changes}.
    }
    \label{tab:forecasting_quality_change}
    \begin{tabular}{lcc}
        \toprule
        \multirow[b]{2}{*}{\makecell{Chronos-2\\Layer of 12}} & \multicolumn{2}{c}{GIFT-Eval CRPS $\Delta$ (\textdownarrow{})} \\
        \cmidrule(lr){2-3}
         & Median & Geom. Mean \\
        \midrule
        3\phantom{0} (early) & +20.19\% {\scriptsize$\pm$2.60} & +27.24\% {\scriptsize$\pm$1.46} \\
        7\phantom{0} (mid)   & +16.84\% {\scriptsize$\pm$2.12} & +25.05\% {\scriptsize$\pm$2.09} \\
        11 (late)            & +\phantom{0}8.73\% {\scriptsize$\pm$1.19} & +14.39\% {\scriptsize$\pm$2.58} \\
        \midrule
        Geom. Mean                 & - & +22.23\% {\scriptsize$\pm$1.88} \\
        \bottomrule
    \end{tabular}
\end{table}

\densePar{Expansion Factor.}
Since \Cref{fig:sweeps_main:expansion_factor} showed Zeitgeist to be very robust across many sizes of the latent space, confirming the findings of \citet{yildirim2026superposition}, we opted for a moderate $4\times$ while limiting its size.
\densePar{Sparsity Parameter.}
Selecting $k$ has grave and monotonically systematic impacts on the latent space~(see \Cref{fig:sweeps_main:k}).
Firstly, reconstruction quality substantially improves with the added capacity of a larger $k$.
However, mono-geometricity and locality strongly benefit from increased sparsity (lower $k$).
Overall, we find our baseline $k=4$ to match $k=2$ at layers three and eleven on those metrics, while offering substantially lower FVU.
\densePar{Training and Probing Corpus.}
Choosing the right training and probing data is key to a faithful representation of a foundation model's representations and the search for interpretable features.
We compare KernelSynth-only and mixed-corpus atlases, using each corpus for both SAE training and feature characterization.
We base our experiments on KernelSynth because of its diverse range of shapes.
\Cref{tab:data-mix-comparison} shows the effect of additionally supplying a subset of the real-world GIFT-Eval pretrain data as well:
The reconstruction quality~(FVU) on this more extensive domain remains similar, while substantially more features are mono-/duo-geometric.
Slightly fewer features are local in earlier layers, and more in later ones.
Together with the added realism, this motivated including GIFT-Eval pretrain data as our baseline.
\densePar{SAE Architecture.}
\Cref{app:sec:res:hps} shows that T-SAE offers a good trade-off between decent reconstruction quality, many mono-geometric features, and high hop-0 locality across layers.
\densePar{Further Details.}
In addition, \Cref{app:sec:res:hps} investigates the effect of several different training step counts and different temporal loss configurations.

\subsection{Insights Across TSFMs and Families~(Q3)}
\label{sec:cross-tsfm-depth}

With the SAE recipe fixed, we can use Zeitgeist to examine how representations evolve across model depths and architectures.
In \Cref{fig:tsfm_model_overview}, we observed that certain families exhibit distinct characteristics, such as the Chronos models showing comparatively high mono-/duo-geometricity and overall lower locality.
Here, we build on these measurements to compare representative TSFMs at different depths.

\pagebreak

\begin{figure}[t]
  \centering
  \begin{subfigure}[t]{0.32\linewidth}
    \centering
    \includegraphics[width=\linewidth]{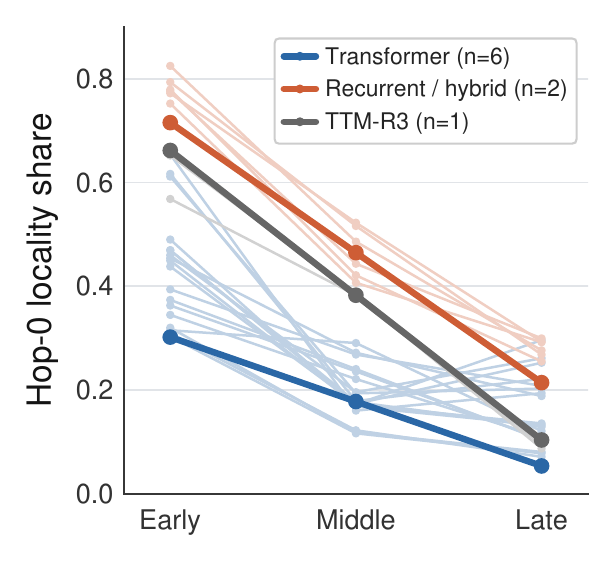}
    \caption{Hop-0 locality}
  \end{subfigure}\hfill
  \begin{subfigure}[t]{0.32\linewidth}
    \centering
    \includegraphics[width=\linewidth]{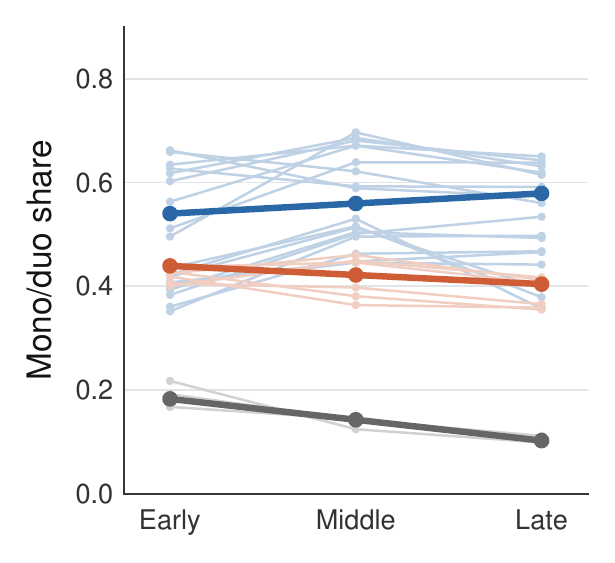}
    \caption{Mono- and duo-geometricity}
  \end{subfigure}\hfill
  \begin{subfigure}[t]{0.32\linewidth}
    \centering
    \includegraphics[width=\linewidth]{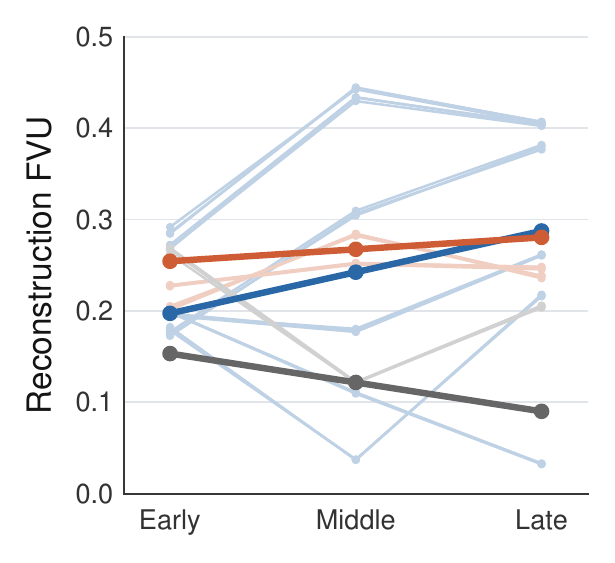}
    \caption{Reconstruction FVU}
  \end{subfigure}
  \caption{\textbf{Feature profiles across model depth.}
  Thin lines show the three SAE-seed profiles for each model; thick lines summarize families using median per-model Theil--Sen slopes.
  Shares use features classified by the respective analysis; lower FVU is better.}
  \label{fig:cross-tsfm-depth-profiles}
  \vspace{-0.5\baselineskip}
\end{figure}

\Cref{fig:cross-tsfm-depth-profiles} reveals a consistent trend:
The share of hop-0 features decreases from early to late layers across all models, indicating increasing dependence on context beyond the activating patch.
Geometricity follows a different pattern.
The combined mono-/duo-geometric share remains broadly stable in Transformers and recurrent models, but decreases in TTM-R3.
Thus, a broader context dependence can coexist with similarly concentrated activating shapes: locality and geometricity capture distinct aspects of the learned representations.
Reconstruction fidelity provides a complementary perspective.
The FVU is higher in later layers than in early layers across all non-TTM models, showing that later activations are generally reconstructed less accurately.
However, this effect is disconnected from the forecasting degradation~(see \Cref{tab:forecasting_quality_change}), which is worse in more early layers.
In summary, depth consistently shifts features away from patch-local behavior, while changes in their activating geometries differ across architectures.

\subsection{An Example Feature from Auto-Interp~(Q4)}
\label{sec:results:example_features}

\begin{figure}[tbp]
    \centering
    \begin{subfigure}[t]{0.30\linewidth}
        \centering
        \includegraphics[width=\linewidth]{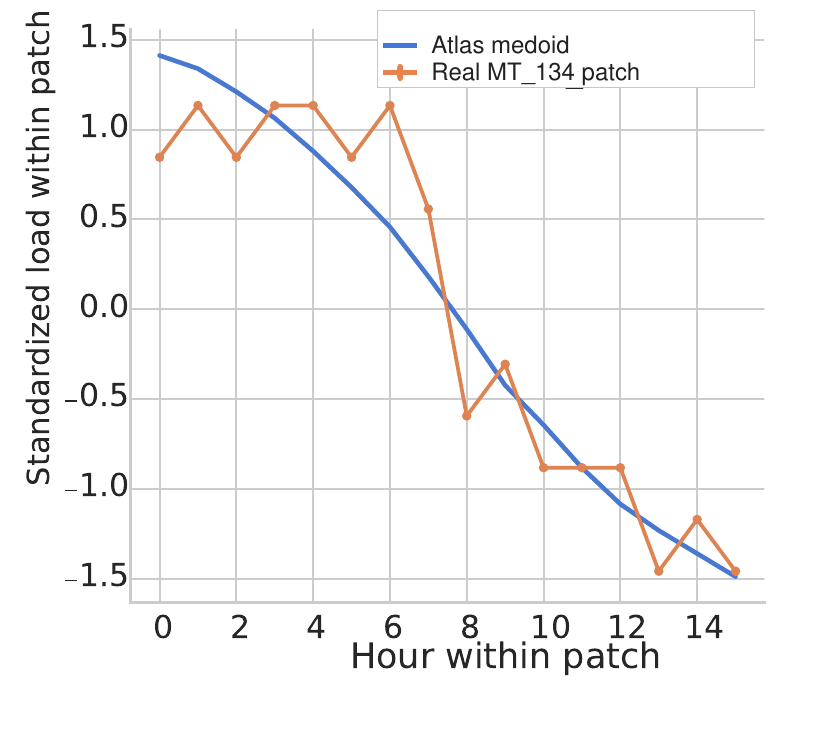}
        \caption{Dominant-cluster medoid and activating patch from meter MT\_134, standardized separately.}
        \label{fig:feature2735_atlas}
    \end{subfigure}\hfill
    \begin{subfigure}[t]{0.65\linewidth}
        \centering
        \includegraphics[width=\linewidth, trim=21bp 13bp 4.5bp 3bp, clip]{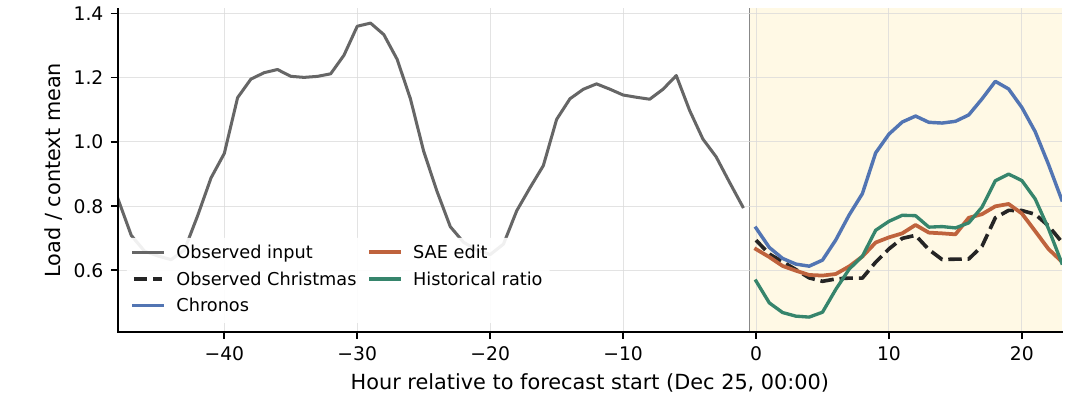}
        \caption{Electricity demand forecasts on Christmas Day across 366 meters, normalized by each meter's context mean.
        The past 48 observed hours are followed by the shaded 24-hour forecast horizon.}
        \label{fig:christmas_forecast_main}
    \end{subfigure}
    \caption{\textbf{Zeitgeist enables inspecting learned features and steering forecasts.}}
    \label{fig:feature_forecast}
\end{figure}

The preceding analyses summarize entire dictionaries.
We now illustrate how Zeitgeist makes an individual feature inspectable by combining activating geometry, an automatic caption, firing frequency, locality, and positional affinity.
\Cref{fig:feature2735_atlas} shows feature~2735 from the layer-3 T-SAE of Chronos-2, captioned ``smooth downward curves and broad humps.''
Of 995 sampled activating patches, 77.4\% belong to a cluster of smooth declines, satisfying our mono-geometric criterion; a smaller cluster of broad humps accounts for 11.8\%.
The figure pairs the dominant cluster's medoid with an activating electricity-meter patch, showing their similar downward shapes after standardization, grounding the caption in observed examples.
Across the probing corpus, the feature fires on 0.47\% of patches.
Its positional profile is not confined to a single context location, and the locality test classifies it as hop-3 local.
Its activations across a meter's context from the example in the next section are shown in \Cref{fig:feature2735_context_codes}.
\looseness=-1

In the next section, we connect its inspection to intervention.
For instance, in a separate comparison it ranked seventh among 3{,}072 features by the absolute mean SAE-code difference between historical Christmas and same-weekday reference histories.
It was thus selected for the electricity intervention.
In summary, the Zeitgeist atlas describes patterns associated with activation, while steering tests the forecast consequences of increasing or decreasing specific latent features.

\subsection{Targeted Steering of Forecasts~(Q5)}
\label{sec:results:targeted_steering}

Moving from inspection to intervention, we use sparse decoder directions as an interpretable interface to steer a frozen forecaster without modifying its parameters or observed inputs~(\Cref{sec:meth:downstream_applications}).
We investigate whether these directions can recover known intervention effects and incorporate prior knowledge into real-world forecasts.

\densePar{Validating Effects with Known Dynamics.}
To assess whether sparse steering recovers known intervention effects, we generate matched control and treated series using a four-state linear system with 512 observed steps and a 128-step forecast horizon.
Eight intervention rules apply positive or negative impulses to the level, velocity, cosine, or sine state at the start of the final 16-step context patch.
Both series share process and observation noise, allowing us to isolate the true intervention effect $\bm\Delta^*$~(\Cref{app:sec:steering_synthetic}).
For each rule, we estimate a steering direction from the mean signed difference in SAE activations between treated and control series at the final context token.
We retain the $K$ largest-magnitude coordinates in \Cref{eq:steering_additive_edit} and select $K\in\{1,3,5\}$ and the steering gain on a validation set.
At test time, we apply the corresponding fixed edit to the final control token and compare the resulting forecast with the native model's forecast given the treated series.

Let $\hat{\bm y}_c$, $\hat{\bm y}_t$, and $\hat{\bm y}_e$ denote the median control, treated, and edited-control forecasts.
We measure how closely the native response $\hat{\bm y}_t-\hat{\bm y}_c$ and the steered response $\hat{\bm y}_e-\hat{\bm y}_c$ recover $\bm\Delta^*$, averaging absolute errors over the forecast horizon, pairs, and intervention rules.
Steering just one to five SAE features recovers intervention effects more accurately than the native model observing the treated series.
Effect MAE decreases by 13.4\%, from 0.0468 to 0.0406~(\Cref{fig:synthetic_effect_error}), with a paired difference of $-0.0063$ and a 95\% bootstrap interval of $[-0.0071,-0.0054]$.
The largest improvements occur for level, velocity, and cosine interventions.
Expanding the feature search yields only marginal further gains (0.0404), while a zero-effect baseline scores 0.0647.
Steering also improves forecast accuracy against the realized treated future, reducing MAE from 0.1055 to 0.1025~(\Cref{app:sec:steering_synthetic}).

\begin{figure}[tbp]
    \centering
    \includegraphics[width=0.75\linewidth]{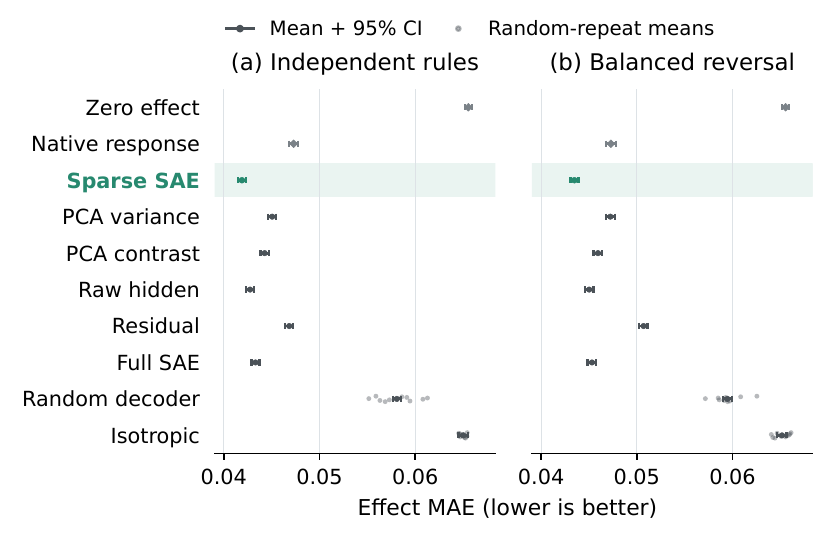}
    \caption{\textbf{Sparse SAE edits achieve the lowest intervention effect MAE.}
    Results on 6,144 held-out pairs per setting.
    Bars show 95\% paired bootstrap intervals with fixed checkpoints and steering directions.
    Small dots indicate the means of ten random repeats.}
    \label{fig:synthetic_fresh_comparison}
\end{figure}

\densePar{Comparison with Alternative Steering Directions.}
Does the sparse feature representation itself contribute to effective steering?
We compare eight steering methods across three independently generated datasets, keeping the Chronos-2 and SAE checkpoints fixed.
Sparse SAE edits achieve the lowest effect MAE both when fitting separate directions for positive and negative interventions (0.0419) and when reversing a shared direction (0.0435; \Cref{fig:synthetic_fresh_comparison}).
Raw hidden-state edits reach 0.0427 and 0.0450, and PCA-contrast edits reach 0.0443 and 0.0459, respectively.
Selection details and gain diagnostics appear in \Cref{app:sec:steering_fresh}.

We further examine how reversing the steering direction affects a real ERCOT WEST load forecast using one SAE feature in Chronos-2 and three in TimesFM-3.
\Cref{app:sec:steering_west} compares the resulting forecast quantiles with those obtained from matched PCA and random directions.

\densePar{Repairing A Known-Date Electricity Forecast.}
Calendar events provide a natural application of forecast steering.
While the timing of Christmas is known in advance, its effect on electricity demand has yet to appear in the observed series.
We incorporate this knowledge into Chronos-2 through a single SAE feature, without supplying a holiday covariate.
For each meter, we forecast Christmas Day demand from the preceding 512 hourly readings ending on Christmas Eve.
We identify candidate features by contrasting Christmas and reference periods in 2011--12.
Validation on 2013 data selects feature~2735, a steering gain of~8, and the final eight context tokens.
We add the feature's norm-rescaled decoder direction at these positions~(\Cref{app:sec:steering_electricity}).
On Christmas Day 2014, steering a single feature reduces mean normalized MAE by approximately 41\%, from 0.323 to 0.191, improving forecasts for 303 of 366 meters~(\Cref{fig:christmas_forecast_main}).
The steered forecast also outperforms a historical-ratio baseline (0.243).
We normalize each meter's MAE by its context mean before averaging.
\Cref{app:sec:steering_electricity} provides baseline construction, meter-level results, and gain sensitivity.

\section{Conclusion}
\label{sec:conclusion}

We introduce Zeitgeist, an unsupervised interpretability and steering framework based on sparse encodings of TSFMs' hidden activations, which are mapped into an inspectable atlas of temporal properties.
We show that this extraction of activating geometry, captions, firing frequency, locality, and positional affinity is applicable across SAE architectures and nine TSFMs, spanning three architectural families.
Across TSFMs, stronger sparsity favors local, geometrically concentrated features at the cost of reconstruction fidelity.
Furthermore, patch-local features become less common at greater depth, while changes in geometricity differ across architectures.
Finally, sparse decoder edits enable synthetic-effect recovery and steered forecasts relative to the native model, without changing model parameters or observed inputs.

\densePar{Limitations.}
The Zeitgeist atlas characterizes observed activations rather than providing a complete causal account of forecasting.
Furthermore, the feature descriptions depend on the probing corpus, standardized patch geometries omit absolute amplitudes, and patch-level features cannot natively capture longer temporal dependencies.
Finally, there is a fundamental conflict between reconstruction accuracy and ease of interpretability.
The presented results along the different atlas axes, therefore, depend on the fidelity of the sparse representation.

\densePar{Future Work.}
Immediate next steps include varying input lengths, strides, and patch sizes~\citep{feng2026kairos};
analyzing state-space foundation models~\citep{graf2026flowstatesamplingrateequivarianttimeseriesforecasting};
and extending SAEs beyond the residual stream to other modules within each block~\citep{odonnat2026probing}.
Another open question is whether pretrained foundation models and task-specific forecasters such as xLSTM-Mixer~\citep{kraus2025xlstmmixer} learn similar temporal features on the same inputs.
Further directions include tracing feature interactions across layers and extending the atlas to multivariate and multimodal representations, such as the ones in time series question answering~\citep{divo2025quants}.
Connecting captions to validated interventions could also enable language-guided forecast control.

\subsubsection*{Acknowledgments}
This work received funding from the German Research Foundation~(DFG) through the Priority Program SPP 2422 within the subproject \enquote{KIWi-SP}~(KE 1686/10-1), the German Federal Ministry for Economic Affairs and Energy~(BMWE) and the European Union -- NextGenerationEU -- through \enquote{EU-SAI: Souveräne KI für Europa}~(grant number 13IPC040G), the BMFTR project \enquote{XEI}~(FKZ 16IS24079B), and the Honda Research Institute EU.
The work has also benefited from discussion at the Cluster of Excellence \enquote{Reasonable AI}~(EXC-3057), funded by the DFG under Germany's Excellence Strategy, and at the DYNAMIC center funded by the LOEWE program of the Hessian Ministry of Science and Arts~(grant number LOEWE1/16/519/03/09.001(0009)/98).
The TU Eindhoven authors received support from their Department of Mathematics and Computer Science and the Eindhoven Artificial Intelligence Systems Institute.

Emojis and icons were designed by \href{https://openmoji.org}{OpenMoji} -- the open-source emoji and icon project -- under the \href{https://creativecommons.org/licenses/by-sa/4.0}{CC BY-SA 4.0 License}.

\subsection*{AI use statement}

In this work, we used generative AI tools to assist in developing the software implementation of the presented method, to provide feedback on the research methodology and experiments, and to provide writing assistance and feedback on the manuscript.
We have not used generative AI tools to generate, clean, or reformat any data sets; develop theoretical models or the method's conceptual frameworks; formulate, prove, or write down mathematical claims; propose or refine any hypotheses; assist with translation; support qualitative or thematic data analysis; or interpret scientific results.
Additionally, we used generative AI tools to create and edit the code that renders the presented figures.
All AI-assisted work was carefully reviewed and verified by the authors for correctness.
This includes checking all generated or edited code to ensure it correctly corresponds to the method presented in the paper.
We take responsibility for the final content of this work, including text, claims, or artifacts produced with the aid of generative AI.
Furthermore, Zeitgeist leverages LLMs to caption the extracted SAE features~(\Cref{sec:meth:feature_analysis}).

\subsection*{Ethics statement}

The aim of our work is to advance the frontier of interpretability in machine learning methods, and more concretely, for Time Series Foundation Models.
Although enhanced interpretability is a critical ingredient for the responsible use of machine learning methods in future applications, especially foundation models trained on large corpora of data from various sources and domains, there are potential nefarious uses to consider.
Namely, while revealing biases and negative patterns in foundation models may help steer their reasoning in forecasting or classification tasks, it may be exploited by adversarial entities to bias them towards malicious purposes via targeted context poisoning or adversarial perturbations.
Furthermore, data protection may be an issue when models have been trained on sensitive data that could be leaked through improved interpretability methodologies, such as those presented in this work.
Hence, we encourage both further research into interpretability and the use of model insights for downstream tasks, as well as the cautious use of these methods in tandem with the necessary transparency and accountability when employing TSFMs.

\subsection*{Reproducibility statement}

We ensure the reproducibility of our work as follows.
First, we build our experiments exclusively on open-weight models and datasets, as referenced in \Cref{sec:exp}, that are freely available rather than behind limited access or a paywall.
Second, we meticulously list all configuration details, such as the data mixing procedure and any hyperparameters, in the corresponding sections~(\Cref{sec:exp,app:sec:exp_details}).
Third, our implementation and results are made freely available alongside this work (see \linkCode{}), including the code used for training, experiments on the proposed method, its ablations, and permissively usable checkpoints~(\linkCheckpoints{}).
Finally, our implementation includes a user interface that helps users of our method intuitively explore the resulting data, i.e., the extracted SAE features and their properties.

\bibliography{references}
\bibliographystyle{iclr2027_conference}

\clearpage
\appendix
\crefalias{section}{appendix}
\crefalias{subsection}{subappendix}
\crefalias{subsubsection}{subsubappendix}
\section{Methodological Details}
\label{app:sec:method_details}

\subsection{Sparse Autoencoders for Temporal Dictionary Learning}
\label{app:sec:meth:sae}

We train sparse autoencoders (SAEs) on the hidden states $\bm{x}\in\mathbb{R}^{d_{\mathrm{model}}}$ extracted as described in \Cref{sec:meth:extracting}, keeping the underlying TSFM frozen.
A linear encoder $E(\bm x) = \bm{W}_{\mathrm{enc}}(\bm x-\bm{b}_{\mathrm{dec}}) + \bm b_{\mathrm{enc}} = \bm{f}$ maps each hidden state into an overcomplete latent space, and a linear decoder $D(\bm h) = \bm{W}_{\mathrm{dec}}\bm h + \bm b_{\mathrm{dec}} = \hat{\bm x}$ reconstructs it from the resulting sparse representation:
\begin{equation}
    \mathrm{SAE}(\bm x) = D(\sigma(E(\bm x))) \;,
\end{equation}
where $\bm{W}_{\mathrm{enc}}\in\mathbb{R}^{d_{\mathrm{sae}}\times d_{\mathrm{model}}}$, $\bm{W}_{\mathrm{dec}}\in\mathbb{R}^{d_{\mathrm{model}}\times d_{\mathrm{sae}}}$, and $\bm h$ is obtained by the non-linearity $\sigma$.
The columns of $\bm{W}_{\mathrm{dec}}$ form a learned dictionary, expressing each reconstruction as a sparse linear combination of dictionary vectors.
Each decoder column $\bm{W}_{\mathrm{dec}}[:,j]$ is kept at unit norm during training by projecting out the parallel gradient component and renormalizing after each step.
Importantly, we train without supervision from temporal concepts, preventing bias from specifying incomplete concept sets, as in linear probing.

\paragraph{Batch-level sparsity.}
Following \citet{bussmannBatchTopKSparseAutoencoders2024}, we use BatchTopK throughout to enforce sparsity across a batch rather than independently for each hidden state.
For a batch of $N$ samples, let $\bm{F}=[\bm{f}_1,\ldots,\bm{f}_N]$.
The sparse activation matrix is $\bm{H}=[\bm{h}_1,\ldots,\bm{h}_N] = \operatorname{BatchTopK}_{k}(\bm{F}) = \sigma(\bm{F})$.
The operator retains the $Nk$ largest entries across the entire matrix and sets the remaining entries to zero.
Individual samples can therefore activate more or fewer than $k$ features while sharing a batch-level sparsity budget.
At inference, the batch-dependent selection is replaced by a calibrated activation threshold $\theta$, allowing each hidden state to be encoded independently of other samples.
After training, we freeze $\theta$ and store each SAE as a JumpReLU SAE.

\paragraph{Nested dictionary learning.}
Sparse reconstruction does not explicitly preserve features at different levels of abstraction.
Matryoshka SAEs~\citep{bussmann2025matryoshka} address this by requiring nested prefixes of a shared dictionary to reconstruct the input.
Let $\mathcal{M}=\{m_1,\ldots,m_J\}$, with $m_1<\cdots<m_J=d_{\mathrm{sae}}$, denote the prefix sizes.
We define
\begin{equation}
        \mathcal{L}_{\mathrm{recon}}(\mathcal{M})
        = \frac{1}{N}
        \sum_{i=1}^{N}
        \sum_{m\in\mathcal{M}}
        \left\|\bm{x}_i-\hat{\bm{x}}_i^{(m)}\right\|_2^2 
        \quad\text{with } 
        \hat{\bm{x}}_i^{(m)} = \bm{W}_{\mathrm{dec}}[:,1\!:\!m]\,\bm{h}_i[1\!:\!m] + \bm{b}_{\mathrm{dec}}
        \;.
    \label{eq:sae:nested_reconstruction}
\end{equation}
The sparse code is computed once using the full dictionary and reused for all nested reconstructions.
Smaller prefixes must reconstruct the input without relying on later features, encouraging early features to capture broadly applicable structure while allowing later features to specialize.

\paragraph{Temporal dictionary learning.}
Following Temporal Sparse Autoencoders (T-SAEs; \citet{bhalla2026temporalsae}), we extend the reconstruction objective in \Cref{eq:sae:nested_reconstruction} with temporal consistency, using $\mathcal{M}=\{r,d_{\mathrm{sae}}\}$ with $1\leq r<d_{\mathrm{sae}}$.
We denote the high-level prefix by $\bm{h}_i^{\mathrm{H}}=\bm{h}_i[1\!:\!r]$ and refer to the remaining features as low-level features $\bm{h}_i^{\mathrm{L}}$.
We form $B$ pairs from consecutive patches $(\bm{x}_{i},\bm{x}_{i}^-)$ within the same time-series window, so that $N=2B$.
Using paired high-level codes $\bm{h}_i^{\mathrm{H}}$ and $\bm{h}_i^{\mathrm{H},-}$, we define the symmetric contrastive loss and their cross-pair similarities with temperature $\tau>0$ as
\begin{equation}
    \mathcal{L}_{\mathrm{temp}}
    = -\frac{1}{N}
    \sum_{i=1}^{B}
    \left[
        \log
        \frac{\exp(C_{ii})}
        {\sum_{j=1}^{B}\exp(C_{ij})}
        +
        \log
        \frac{\exp(C_{ii})}
        {\sum_{j=1}^{B}\exp(C_{ji})}
    \right] \text{with }
    C_{ij}
    = \frac{
        (\bm{h}_i^{\mathrm{H}})^{\top}
        \bm{h}_j^{\mathrm{H},-}
    }{\tau}\;.
    \label{eq:sae:temporal_loss}
\end{equation}
This loss favors similarity within matched temporal pairs relative to other pairings in the batch.
It acts only on the high-level codes; low-level features receive no direct temporal-consistency penalty.
Our motivation is to encourage features that capture structure shared across patches while retaining capacity for patch-specific variation.

\pagebreak

\paragraph{Training objectives and comparison variants.}
All variants optimize the joint training loss
\begin{equation}
    \mathcal{L}
    = \mathcal{L}_{\mathrm{recon}}(\mathcal{M})
    + \lambda_{\mathrm{temp}}\mathcal{L}_{\mathrm{temp}}
    + \lambda_{\mathrm{aux}}\mathcal{L}_{\mathrm{aux}},
    \label{eq:sae:training_objectives}
\end{equation}
where $\mathcal{L}_{\mathrm{aux}}$ trains dead features to reconstruct full-dictionary residuals and is averaged over all $N$ states~\citep{bussmannBatchTopKSparseAutoencoders2024}.
BatchTopK uses $\mathcal{M}=\{d_{\mathrm{sae}}\}$; both BatchTopK and Matryoshka omit the temporal term ($\lambda_{\mathrm{temp}}=0$).
We use T-SAE as the main method and the others as ablations, with training settings, including $\tau$, specified in the experimental setup.
The learned features are characterized after training to form the atlas in \Cref{sec:meth:feature_analysis}.

\subsection{Robust Identification of Locality in Features}
\label{sec:app:meth:locality}

To assess whether a latent feature $j \in \{1,\dots,d_{\mathrm{sae}}\}$ is global or local, one approach is to perturb the neighborhoods of the tokens where our feature of interest fires and observe whether it continues or ceases to activate.
Here, \emph{firing} means that the feature's SAE activation $h_j$ at the respective patch is strictly positive.

In practice, we test each feature on up to $K$ distinct series $\bm{s}^{(k)}$ from its firing index, choosing those with the highest peak activation.\footnote{In the future, sequential testing algorithms could further reduce the computational effort~\citep{wald1945}.}
The test therefore refers to the feature's strongest activations rather than to a uniform sample of all activating series.
For each $\bm{s}^{(k)}$, we i.i.d. sample a perturbation
\[
    \pi^{(k)} \sim \Pi, \qquad \pi^{(k)} : \R^T \to \R^T
\]
from some fixed distribution of perturbations $\Pi$.
Note that the inferred locality property is, therefore, relative to the chosen $\Pi$.
Any perturbation $\pi^{(k)} \sim \Pi$ needs to ensure that the time steps of the focal patch where feature $j$ activates remain unchanged.
Large sample sizes $K$ would incur substantial computational effort, so next we need to identify a sufficiently large $K$ so that we can be certain that the feature under investigation is local or global.

Abstractly, we generate $K$ samples of a binary variable $Y^{(k)} \in \{0, 1\}$ that is 1 if and only if a feature that fired for $\bm s^{(k)}$ still fires for $\pi^{(k)}(\bm s^{(k)})$.
Let $p = \Pr(Y^{(k)}=1)$ given a feature $j$, activating data, and distribution $\Pi$.
A feature is then deemed local if $p > p_0$, where $p_0 = 0.9$ is a threshold on the fraction of samples that still need to activate $j$ despite perturbation of its neighbors.
Since $p$ is unknown in practice, we base this decision on a finite number of observed samples.
However, we still need to determine how many activating time series we need to find, perturb, and check to reliably categorize feature $j$.

\subsubsection{Experiment Design for Locality Tests}
To this end, we need to precisely specify the hypothesis we are testing.
One key goal of identifying local features is to enable a much simpler analysis of them.
As a consequence, we should conservatively identify borderline features as global rather than local.
Therefore, we define the null hypothesis $H_0$ as $j$ being global, and the alternative $H_1$ that $j$ is local:
\[
    H_0 : p \le p_0
    \qquad \text{vs.} \qquad
    H_1 : p > p_0 .
\]
As we repeatedly sample the binary random variable $Y$, we perform a one-sided exact binomial test at a specified significance level $\alpha = 0.05$.
Concretely, for a given sample size $K$, we determine a critical value
\[
    c(K) := \argmin_{c' \in \mathbb{Z}} \, \Pr\!\left(\mathrm{Bin}(K, p_0) \ge c' \right) \le \alpha ,
\]
allowing us to reject $H_0$ (concluding that $j$ is local) exactly if $\sum_{k = 1}^K Y^{(k)} \ge c(K)$~\citep[Chap.~5.1]{chow2017sample}.
By construction, this has a probability of falsely accepting $H_1$ (labeling a global feature as local), which we strongly seek to avoid, of at most $\alpha$.

To derive the required sample size $K$, we also need to specify the test's power.
Specifically, we require that a feature with true $p \ge p_1 = 0.95$ is detected with probability of at least $1 - \beta = 0.95$.
We can now finally compute $K$ given $p_0$, $\alpha$, $p_1$, and $\beta$ as
\[
    K = \argmin_{K' \in \mathbb{N}} \, \Pr\!\left(\mathrm{Bin}(K', p_1) < c(K') \right) \le \beta
    = 298,
\]
with $c(298) = 277$.
Features with fewer than $K$ indexed firing series are tested at their own sample size $n < K$ with critical value $c(n)$.
Such tests have less power, and for $n < 29$ no outcome can reject $H_0$, i.e., they are conservatively identified as global.

\subsubsection{Appropriate Perturbations to Measure Locality}

\begin{figure}[h]
    \centering
    \vspace{\baselineskip}
    \includegraphics[width=\textwidth]{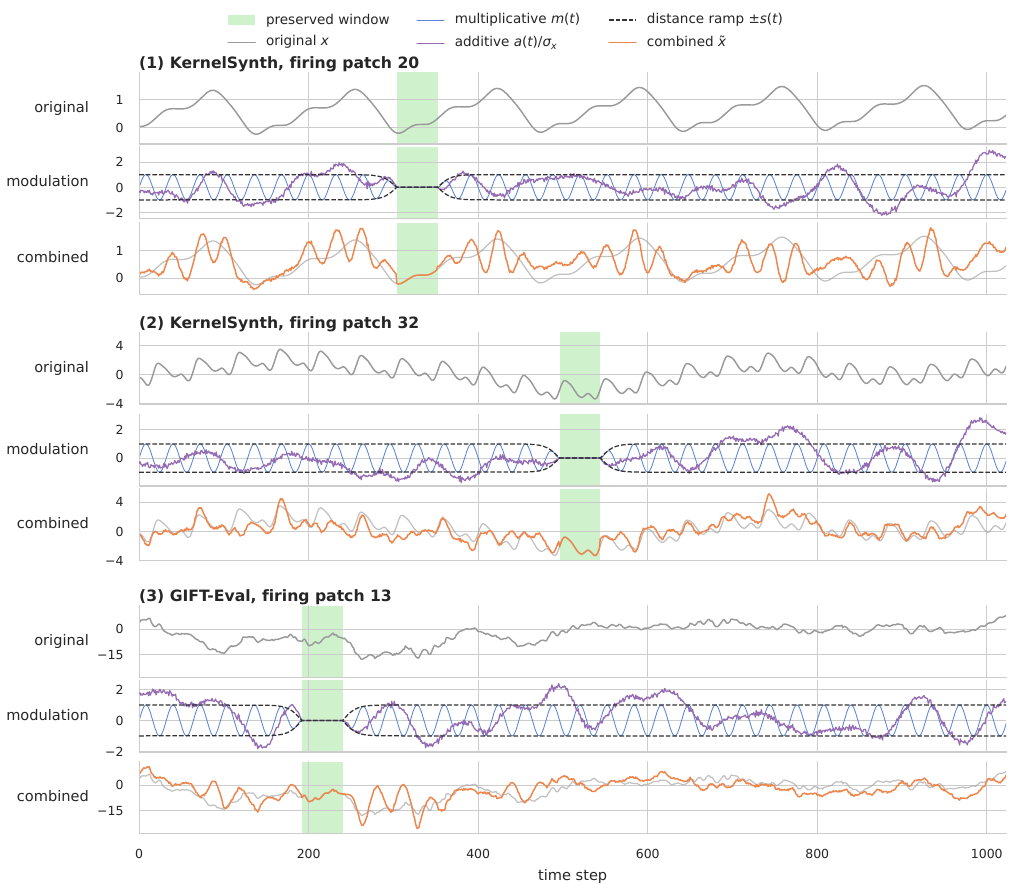}
    \caption{Exemplary modulation for locality test on time series from KernelSynth and GIFT-Eval.}
    \label{fig:modulation}
\end{figure}

The following setup was used to generate the perturbed time series used to assess the locality of a feature:
\[\tilde{s}_t = s_t \cdot \bigl(1 + w_t \, m_t\bigr) + w_t \, a_t.\]
Here, $\bm s$ denotes the original time series, $\bm m$ represents the multiplicative curve (a sine), and $\bm a$ denotes the additive curve (smoothed noise plus white noise).
The weight $w_t \in [0, 1]$ determines the degree to which time step $t$ is perturbed, depending on its distance to the target patch or patches.
This weight is defined by a tanh ramp:
\[w_t = \tanh\!\left(\frac{d_t}{\kappa}\right).\]
In this context, $d_t$ denotes the distance from index $t$ to the nearest target patch, with $d_t = 0$ for indices within a patch.
Consequently, the weight is zero within the retained patches, ensuring they remain unchanged, and increases smoothly toward one as the distance from the patch increases.
The temperature parameter $\kappa$ controls the steepness of this transition; a smaller $\kappa$ results in a more rapid shift from the unperturbed patch to the fully modulated series.
\Cref{fig:modulation} shows some example time series modulations.

Alternative methods for perturbing the time series were also evaluated; however, these approaches produced unrealistic time series.
For instance, replacing relevant patches with those from another time series introduced abrupt and uncharacteristic transitions.
To maintain the perturbed time series within the domain of the original series and the sampling dataset, these alternatives were excluded.

\clearpage

\subsection{Prompts Used in Captioning}
\label{app:sec:captioning_prompts}

We used the following two prompts for the SAE feature captioning described in \Cref{sec:meth:feature_analysis} (here, for patch size 16).
For the summarizing prompt, we used structured generation to enforce the output format: a title and a list of groups, each with a description, a percentage, and its member clusters.

\begin{llmprompt}{Cluster System Prompt}
You are a captioning system for short numeric time series (exactly 16 points, \
given as a Python-style list of floats, index 0 first, evenly spaced).

Write ONE short phrase (roughly 5-15 words, lowercase, no leading "the time \
series"/"a time series", no trailing period) that captures the single most \
salient pattern in the series. Mention, whenever relevant:
- the overall shape (e.g. sine, ramp, plateau, slope, spike, zig-zag, step, \
alternating values)
- smoothness vs. noisiness (e.g. "smooth", "jagged", "high-frequency")
- approximate start/end or min/max values, rounded to the nearest integer or \
half-integer (e.g. "from about 2 to -1") unless very flat
- WHERE a change happens, as a fraction of the window or a step index (e.g. \
"after two thirds", "until step 10", "in the center half")
- for periodic/oscillating series, the approximate cycle length in steps and \
the value range (e.g. "cycle-length 4 and range 1 to -2")

Output only the phrase itself — no preamble, no explanation, no quotes.

Examples of the target style: \\
- a smooth single-cycle sine \\
- high-frequency alternating values, with lower first and higher last value\\
- smooth, gentle downward curve from about 2 to -1 \\
- smooth downward slope from 2 to -1 after two thirds, then upward to 1 \\
- ramp from -2 to 2, with a plateau in the center half \\
- flat below zero until step 10, then rise to 2 \\
- zig-zag with cycle-length 4 and range 1 to -2 \\
- downward trend from 2 to 0, bottoming near the end then rebounding slightly \\
- smooth broad hump, rising from about -1 to reach 1.5 \\
\end{llmprompt}

\begin{llmprompt}{Summarizing System Prompt}
You summarize what one neuron of a sparse autoencoder over a time series model \
detects. You are given the shape clusters of the input patches that activate it: \
one line per cluster, with its label, its share of the neuron's activations, and \
a short phrase describing that cluster's shape.

Produce two things.

1. A TITLE naming what this neuron actually detects — a short noun phrase \
(roughly 3-10 words, lowercase, no trailing period). It must be CONCRETE. Vague \
catch-alls are forbidden: never answer "diverse", "various shapes", "mixed \
patterns", "multiple patterns" or anything of that kind. If the clusters \
genuinely disagree, name the two or three things instead, e.g. "single-cycle \
sines and late downward spikes". \\

2. GROUPS: the same clusters, merged where merging helps. Merge two or more \
clusters into one group ONLY when the merged phrase is easier for a human to \
read than the individual lines — typically when the clusters describe the same \
shape and differ in one attribute you can generalize into a range. Worked \
examples of good merges:\\
- "smooth downward slope from 2 to -1" + "smooth downward slope from 1.5 to 
-0.5" -> "smooth downward slopes, dropping about 2 to 3 units" \\
- "sharp spike at step 11" + "sharp spike at step 13" -> "a single sharp spike \
in the last third" \\
- "zig-zag with cycle-length 2" + "zig-zag with cycle-length 4" -> \
"high-frequency zig-zag, cycle length 2 to 4"\\
- "flat until step 10, then rise" + "flat until step 12, then rise" -> "flat, \
then a rise after roughly two thirds" \\
- "a smooth single-cycle sine" + "a single-cycle sine starting at its peak" -> \
"one full sine cycle, any phase" \\
Often no merge is possible, and that is fine — then each cluster stays its own \
group, keeping its phrase. Example of a pair that must NOT be merged: "a smooth \
single-cycle sine" + "flat, then a sharp downward spike at the end".

Rules for the groups: use the cluster labels EXACTLY as given, list every given \
cluster in exactly one group, order groups by descending percentage, and set \
each "percentage" to the sum of its members' shares, rounded to a whole number.\
\end{llmprompt}

\section{Experimental Details}
\label{app:sec:exp_details}

\begin{table*}[htp]
    \centering
    \caption{\textbf{Investigated TSFMs.} $T_\mathrm{max}$ is the context length used.}
    \label{tab:tsfm_overview}
    \resizebox{0.9\textwidth}{!}{%
    \begin{tabular}{lllrrrrrrr}
        \toprule
        Family & Name & Reference & $L$ & $T_\mathrm{max}$ & $d_\mathrm{model}$ & Layers & Early & Mid & Late \\
        \midrule
        \multirow{3}{*}{Transformer (enc.)} & Chronos-2          & \citet{ansari2025chronos2} & 16 & 8192  & 768  & 12 & 3 & 7  & 11 \\
                                            & Chronos-2-Synth     & \citet{ansari2025chronos2} & 16 & 8192  & 768  & 12 & 3 & 7  & 11 \\
                                            & Chronos-Bolt (Base) & \citet{ansari2024chronos} & 16 & 2048  & 768  & 12 & 3 & 7  & 11 \\
        \cmidrule(l){1-10}
        \multirow{3}{*}{Transformer (dec.)} & TimesFM-3.0        & \citet{DasKSZ24_TimesFM} & 32 & 15360 & 1280 & 20 & 3 & 11 & 19 \\
                                            & Toto-2.0 (2.5B)     & \citet{khwaja2026toto2} & 32 & 4096  & 2048 & 48 & 3 & 25 & 47 \\
                                            & T0 (beta)           & \citet{meyer2026t0timeseriesfoundationmodel} & 32 & 8192  & 1024 & 24 & 2 & 13 & 23 \\
        \cmidrule(l){1-10}
        \multirow{2}{*}{Recurrent/Hybrid} & TiRex                          & \citet{auer:25tirex} & 32 & 2048  & 512  & 12 & 3 & 7  & 11 \\
                                & TiRex-2                            & \citet{podest2026tirex2} & 32 & 2048  & 512  & 12 & 3 & 7  & 11 \\
        \cmidrule(l){1-10}
        MLP-Mixer & TTM-R3 (2048-96)                                & \citet{laglil2026foundationmodelsfinetuningnew} & 64 & 2048  & 256  & 3  & 1 & 2  & 3 \\
        \bottomrule
    \end{tabular}%
    }
    \vspace{-\baselineskip}
\end{table*}

\subsection{Configuration of Linear Probes}
\label{app:sec:exp_details:linear_probes}
For the linear probing experiments, we used the logistic regression implementation of \textit{scikit-learn}\footnote{\url{https://scikit-learn.org}, version 1.7.2}~\citep{pedregosa2011scikit} with the \texttt{liblinear} solver, regularization strength $C=1.0$, balanced class weights, and learning the intercept term.
Optimization is run with a maximum of 1000 iterations and convergence tolerance \num{1e-4}.
Each temporal concept is treated as a separate binary classification task.
Across all classifiers, we use a shared one-vs-rest, token-level evaluation per concept.
Positives are the tokens inside the concept's motif; all other tokens of the corpus are negatives.
We split the series 80/20, stratified by concept, so no series contributes tokens to both selection and test set.

\subsection{Configuration of Sparse Autoencoders}
\label{app:sec:exp_details:sae}

We explored the hyperparameters in \Cref{tab:sae-hp-grid}.
Settings ablated separately in \Cref{sec:exp,app:sec:res:hps}, such as $k$ and the expansion factor, are not listed.
Beyond the baseline described in \Cref{sec:exp}, we kept the training setup fixed:
We trained all SAEs with a batch size of 4096 hidden states using Adam ($\beta_1=0.0,\ \beta_2=0.999$) \citep{kingmaAdamMethodStochastic2015}.
For T-SAEs, these form $B=2048$ pairs $(\bm{x}_i,\bm{x}_i^-)$ of consecutive patches drawn from within the same series, so the contrastive loss needs no separate positive sampling.
The learning rate $\eta$ was warmed up linearly over the first 5\% of steps, held constant, and decayed linearly to zero over the final 20\%.
We further used a top-k threshold learning rate of 0.01, decoder init norm 0.1, and initialized $\bm b_{\mathrm{dec}}$ to the geometric median of \num{50e3} hidden states.
Dead-feature handling for the auxiliary loss used a window of 1000 steps, and training was run in FP32.
TSFM activations were stored in FP16.
TSFM forward passes ran in FP16 for the Chronos family and T0 and, for numerical stability, in FP32 for all other models.
We used the \textit{SAE Lens} library\footnote{\url{https://github.com/decoderesearch/SAELens}, version 6.51.3}~\citep{bloom2024saelens} implemented in \textit{PyTorch}\footnote{\url{https://pytorch.org}, version 2.14.0}~\citep{Ansel_PyTorch_2_Faster_2024}.
We shuffle the order of blocks of whole series each epoch but not the tokens within a batch, and each step draws all of its tokens from a single training source.
The nested prefix sizes are $\mathcal{M}=\{d_{\mathrm{sae}}/8, d_{\mathrm{sae}}/4, d_{\mathrm{sae}}/2, d_{\mathrm{sae}}\}$ for Matryoshka SAEs and $\mathcal{M}=\{\operatorname{round}(0.2 \cdot d_{\mathrm{sae}}), d_{\mathrm{sae}}\}$ for T-SAEs.

\begin{table}[H]
    \centering
    \small
    \vspace{-0.5\baselineskip}
    \caption{\textbf{Hyperparameters explored in SAE training.}
        The chosen combination is \underline{underlined}.}
    \label{tab:sae-hp-grid}
    \begin{tabular}{ll}
        \toprule
        Hyperparameter & Explored Values \\
        \midrule
        Decoder bias init & \{zero, mean, \underline{geometric median}\} \\
        Activation normalization & \{\underline{none}, scaled to expected norm $\sqrt{d_\mathrm{model}}$\} \\
        Unit-norm decoder columns & \{\underline{enabled}, disabled\} \\
        Learning rate $\eta$ & $\{\num{1e-5}, \num{2e-5}, \num{5e-5}, \num{8e-5}, \underline{\num{1e-4}}, \num{3e-4} \}$ \\
        Loss weight $\lambda_\mathrm{aux}$ & $\{0.5, \underline{1.0}, 4.0\}$ \\
        \bottomrule
    \end{tabular}
    \vspace{-\baselineskip}
\end{table}

\subsection{Computing Platform}
All results were obtained on an \emph{Intel Xeon Platinum 8174} CPU with 96 cores, 1.5 TiB memory, and required less than 10 TiB of disk storage.
All experiments involving GPUs were run on \textit{Nvidia Tesla V100} accelerators with 32GB of VRAM each.
LLM captioning cost about \$1.3 per SAE.

\clearpage

\section{Synthetic Shapes Dataset Visualization}
\label{app:sec:synthetic_shapes_dataset}

\begin{figure}[h]
    \centering
    \begin{subfigure}[t]{0.7\linewidth}
        \centering
        \includegraphics[height=0.8\textheight]{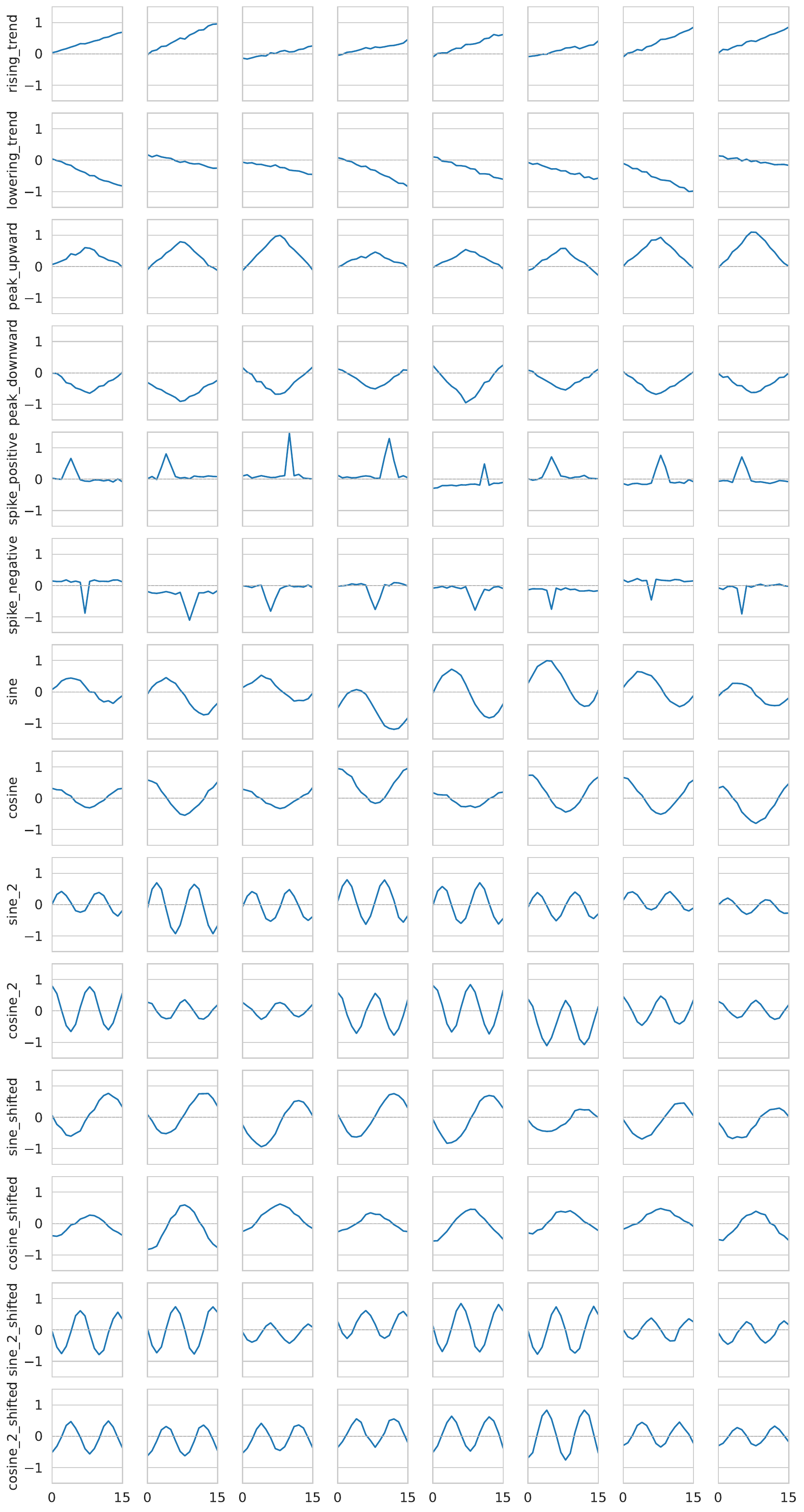}
        \caption{Some sample probing patches.}
        \label{fig:dataset_synthetic:patch}
    \end{subfigure}%
    \hfill%
    \begin{subfigure}[t]{0.25\linewidth}
        \centering
        \includegraphics[height=0.8\textheight,trim=0cm 0cm 20cm 0cm,clip]{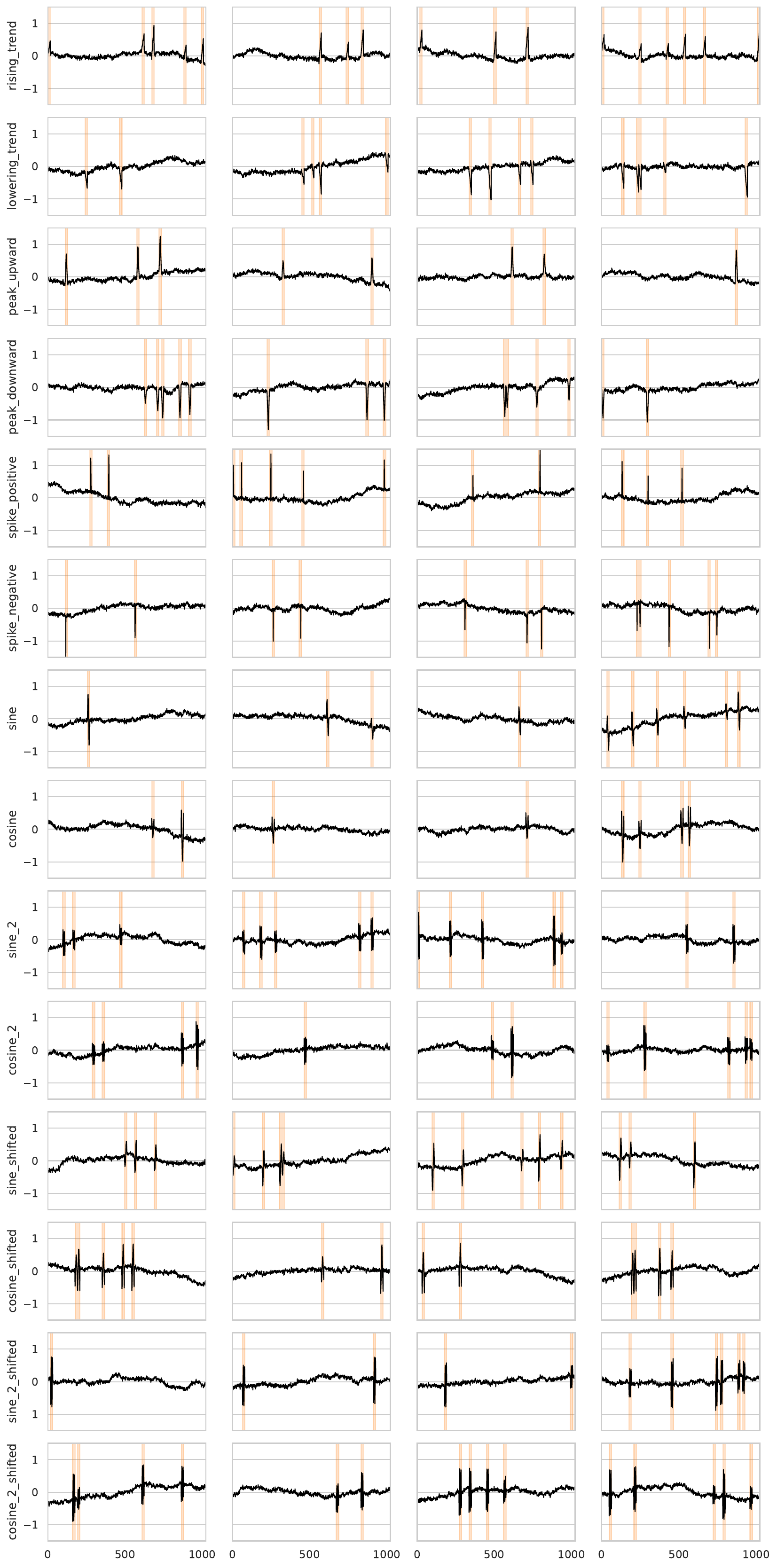}
        \caption{Exemplary time series.}
        \label{fig:dataset_synthetic:full}
    \end{subfigure}
    \caption{\textbf{The synthetic shapes dataset allows simple probing for representations of 14 simple shapes.}
    This shows probing patches~(\subref{fig:dataset_synthetic:patch}) and their embedding in the full time series~(\subref{fig:dataset_synthetic:full}), shaded orange.}
    \label{fig:dataset_synthetic}
\end{figure}

\Cref{fig:dataset_synthetic} visualizes samples from the synthetic dataset of known shapes.
For each concept, we generate 512 time series of a slow random-walk background~($\sigma{=}0.01$) with additive white noise~($\sigma{=}0.03$).
In each series, 1 to 6 non-overlapping patches matching the tokenization boundaries are replaced with the concept pattern.

\clearpage

\section{Extended Results}
\label{app:sec:res}

\subsection{Positional Affinity Across a Dictionary}
\label{app:sec:res:positional_affinity}

\begin{figure}[h]
    \centering
    \includegraphics[width=0.5\linewidth]{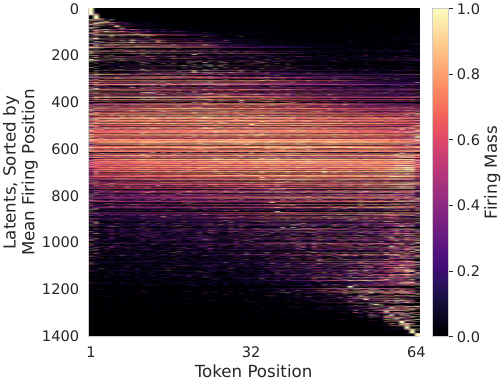}
    \caption{\textbf{Most features fire throughout the context, while few concentrate at its very beginning or end.}
        Each row is the positional profile of one feature, sorted by its mean firing position and rescaled to its maximum for display.
        Only features with a firing rate of at least $10^{-6}$ are shown.}
    \label{fig:positional_heatmap}
\end{figure}

\Cref{fig:positional_heatmap} shows the positional affinity profiles~(see \Cref{sec:meth:feature_analysis}) of the features of the baseline T-SAE on layer~3 of Chronos-2.

\subsection{Finding Hypothesized Shapes}
\label{app:sec:res:finding_known_shapes}

\begin{figure}[h]
    \centering
    \includegraphics[width=\linewidth]{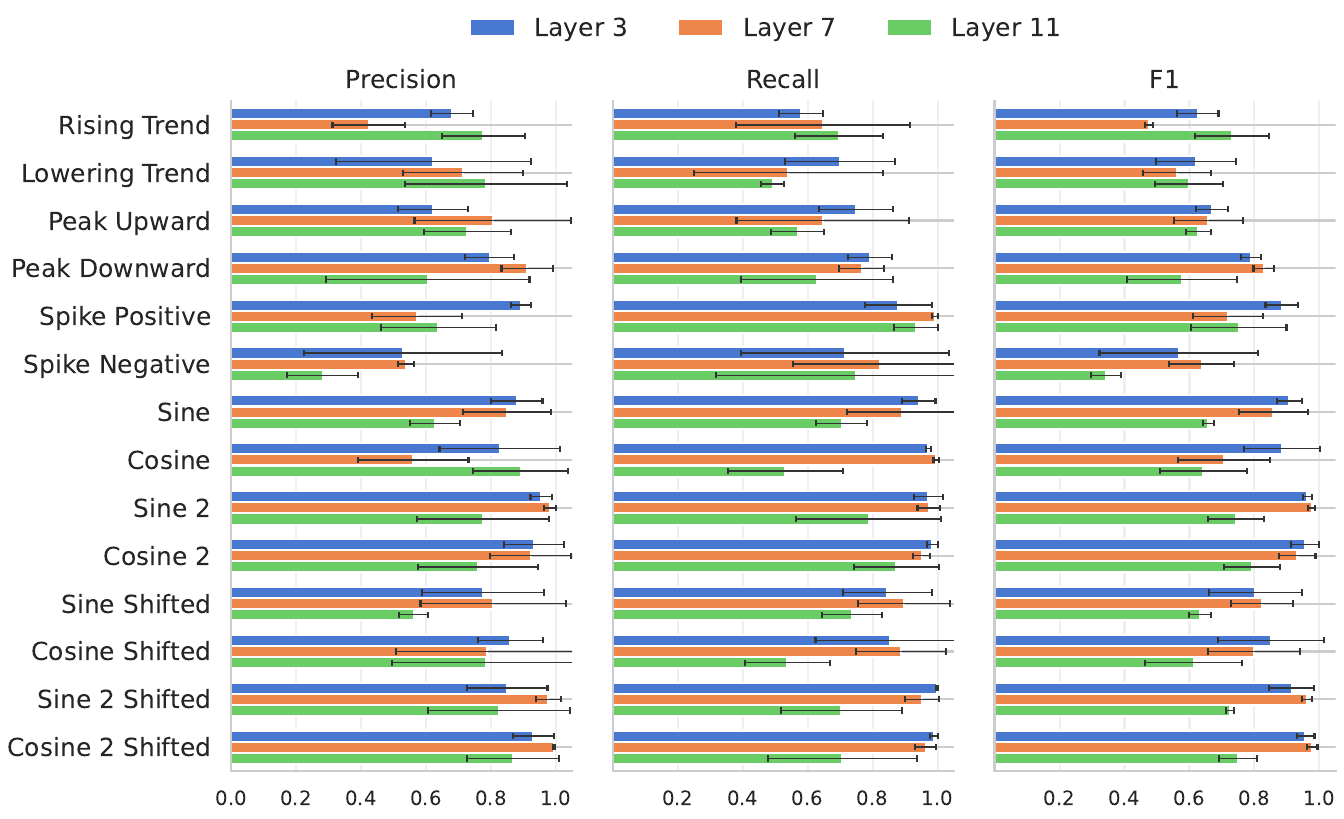}
    \caption{\textbf{SAEs can extract the hypothesized common time series concepts from the synthetic dataset.}
        Corresponding to the T-SAE column of \Cref{tab:synth_concept_recovery}, this shows results from T-SAE on Chronos-2 across early, mid, and late layers.
        Results are aggregated over three seeds.
        Whiskers indicate one standard deviation.}
    \label{fig:sae_synth_concept_recovery}
\end{figure}

\subsection{Results Split by Data Domain}
\label{app:sec:res:forecast_changes}

\begin{figure}[H]
    \centering
    \includegraphics[width=\linewidth]{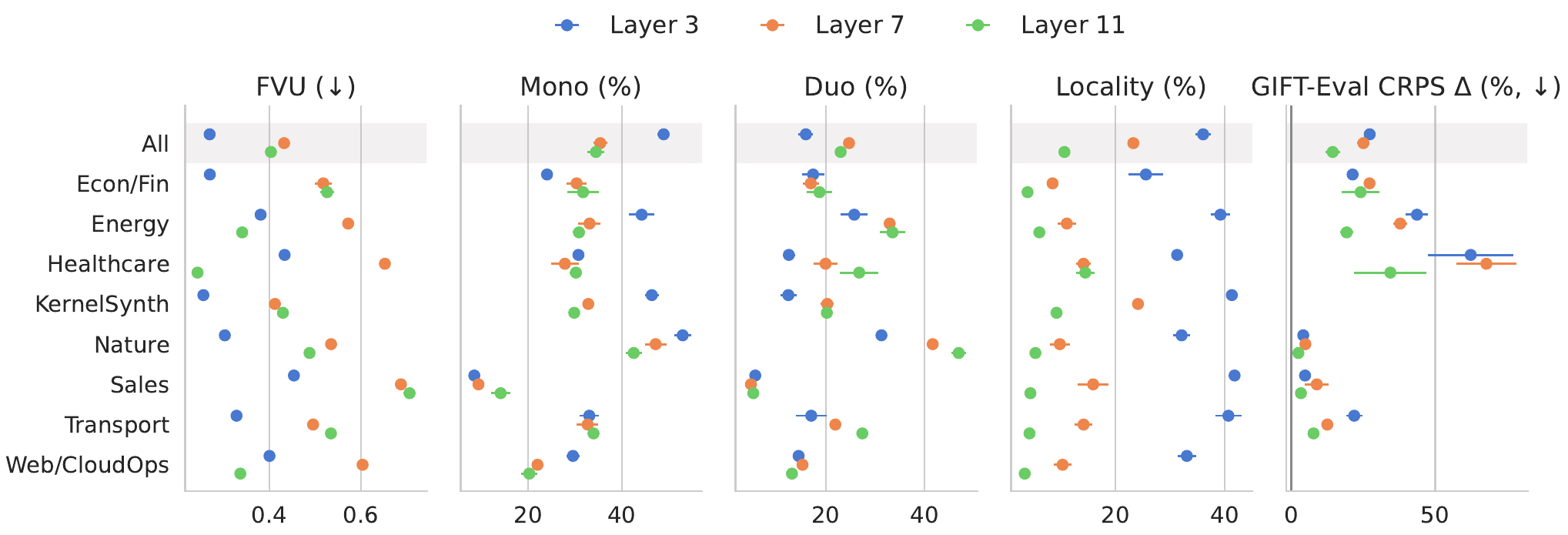}
    \caption{\textbf{All quantitative metrics vary substantially across the different data domains.}
        For instance, healthcare and sales data are both reconstructed less well; however, for sales, reconstruction has only a minimal impact on forecasting.
        FVU uses each domain's own mean as the baseline.}
    \label{fig:forecasting_quality_change_per_domain}
\end{figure}

\Cref{fig:forecasting_quality_change_per_domain} breaks down the findings of \Cref{tab:forecasting_quality_change} by each domain in GIFT-Eval.
It also shows how reconstruction quality, geometricity, and locality vary.
Statistics for KernelSynth are provided for reference.

\subsection{SAE Hyperparameter Visualization}
\label{app:sec:res:hps}

\begin{figure}[htp]
    \centering
    \sweeprow{a}{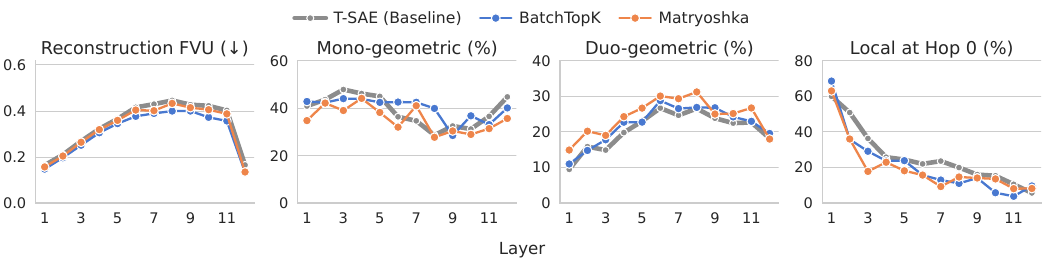}{fig:sweeps_app:sae_architecture}
    \sweeprow{b}{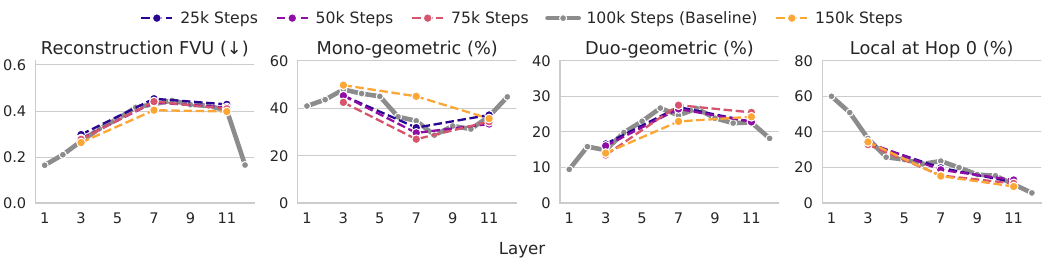}{fig:sweeps_app:step_counts}
    \caption{\textbf{(a)} T-SAE offers a good trade-off with good reconstruction quality, and many mono-geometric and hop-0 local features across layers.
        \textbf{(b)} 100k training steps~($\sim$4.4 epochs) offer a good compromise, after which returns diminish.}
    \label{fig:sweeps_app}
\end{figure}

\paragraph{SAE Architecture.}
We start by comparing the three different architectures introduced in \Cref{sec:meth:sae}.
\Cref{fig:sweeps_app:sae_architecture} motivated our selection of T-SAE.

\paragraph{Training Steps.}
Choosing a sufficient number of training steps while limiting compute effort is key for large-scale experiments like this.
\Cref{fig:sweeps_app:step_counts} shows variations of training steps, where data mixture ratios between runs have been kept constant by sub- or super-sampling.
We chose 100k for all experiments throughout this work.

\begin{figure}[H]
    \centering
    \includegraphics[width=\linewidth]{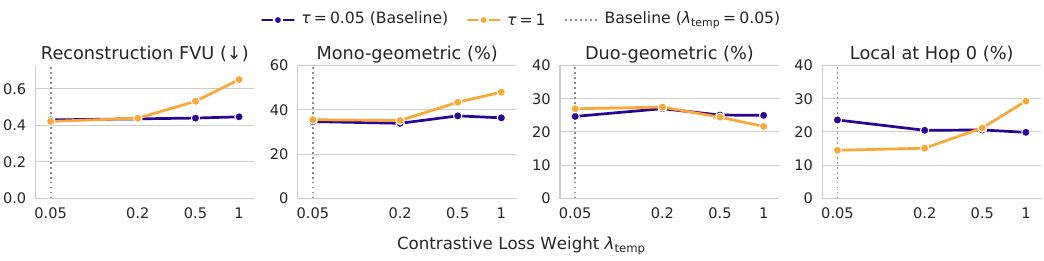}
    \caption{\textbf{Configuration of the coefficients specific to T-SAE.}
        Evaluated on layer~7 of Chronos-2.}
    \label{fig:sweep_temporal_dict_coefficients}
\end{figure}

\newpage
\paragraph{Temporal Dictionary Learning Coefficients.}
\Cref{fig:sweep_temporal_dict_coefficients} motivates our selection of hyperparameters:
First, choosing by the reconstruction quality in the first plot, we fix the temperature to $\tau=0.05$.
Second, we see a limited effect of the temporal contrastive loss weight on mono-/duo-geometricity, while locality is best at our selected $\lambda_\mathrm{temp} = 0.05$.

\section{Human Evaluation of Captions and Summaries}
\label{app:sec:human_study}

To validate the generated captions and summary descriptions, we conducted two human studies.

\begin{figure}[H]
    \centering
    \begin{subfigure}[t]{0.46\linewidth}
        \includegraphics[width=\linewidth]{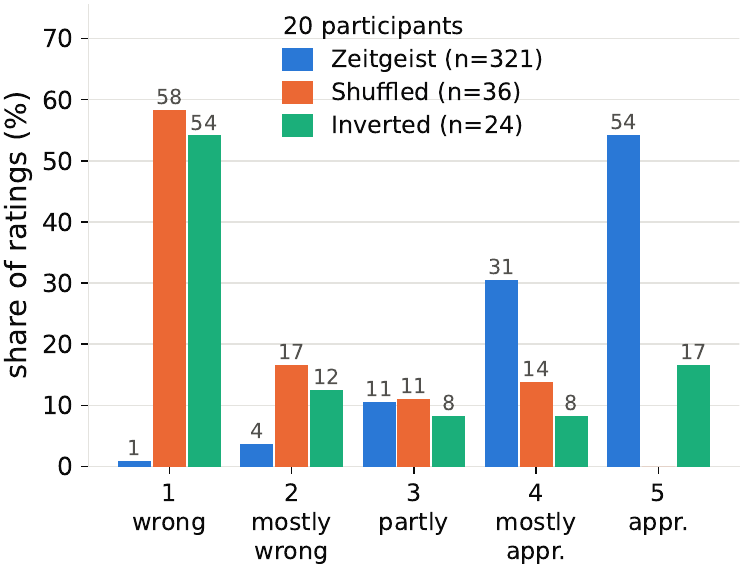}
        \subcaption{Per-cluster captions}
        \label{fig:human-study-captions}
    \end{subfigure}
    \hfill
    \begin{subfigure}[t]{0.46\linewidth}
        \includegraphics[width=\linewidth]{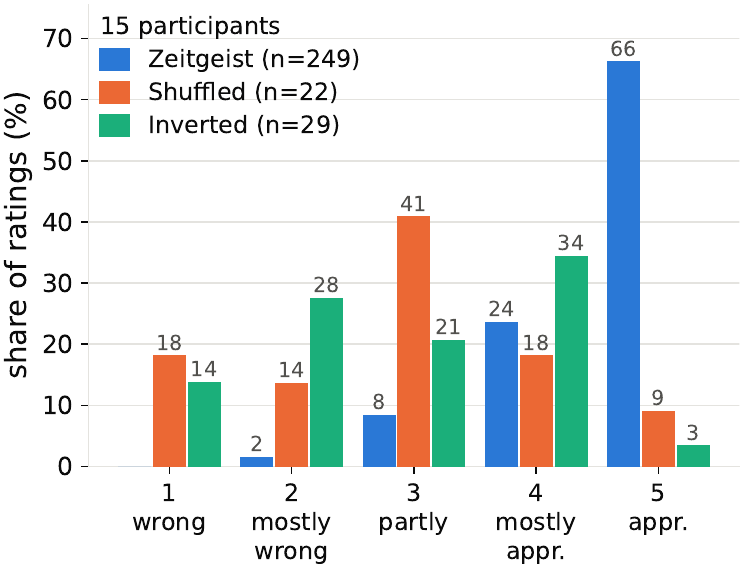}
        \subcaption{Whole-feature summaries}
        \label{fig:human-study-summaries}
    \end{subfigure}
    \caption{\textbf{Human annotators generally found the per-cluster captions~(\subref{fig:human-study-captions}) and whole-feature summaries~(\subref{fig:human-study-summaries}) to be appropriate.}
        They reliably distinguished them from the control groups of shuffled and semantically inverted descriptions.}
    \label{fig:human-study}
\end{figure}

\subsection{Per-Cluster Captioning}

\paragraph{Study Design.}
To validate the generated per-cluster captions, participants were shown a time series together with a caption and asked to rate, on a five-point Likert scale, how well the caption describes the series.
Since annotators may be biased toward accepting captions, we added two control conditions: in the first, captions were randomly shuffled between items, so each series is paired with a caption generated for a different one; in the second, selected properties claimed in the caption were inverted, e.g., an \enquote{upward trend} was changed to a \enquote{downward trend}.
Overall, 20 participants provided 381 ratings over a pool of 222 captions plus a control set comprising 28 shuffled and 20 semantically inverted captions.
\paragraph{Results.}
As shown in \Cref{fig:human-study}~(left), participants rated the true captions substantially higher than the controls, with a mean of 4.3 vs. 2.0 on the five-point scale. 85\% of true captions were rated 4 or 5, while 72\% of control captions were rated 1 or 2.
Inter-annotator agreement was moderate in chance-corrected terms~(Krippendorff's ordinal $\alpha = 0.40$) and high in absolute terms, with co-rating annotators within one scale point of each other in 83\% of cases.
This confirms that annotators reliably distinguished fitting from non-fitting captions and generally deemed Zeitgeist's captions appropriate.
\subsection{Whole-Feature Summarization}
\paragraph{Study Design.}
In a second task, we validated the feature-level textual summaries.
In contrast to the captioning task, participants were not shown the time series themselves; instead, they were presented with the per-cluster captions for a feature and asked to rate how well the provided summary described it.
Overall, 15 participants provided 300 ratings over a pool of 220 summaries, plus a control set comprising 26 shuffled and 23 semantically inverted summaries.
\paragraph{Results.}
As shown in \Cref{fig:human-study}~(right), Zeitgeist's summaries were rated highly (mean 4.5; 90\% received a rating of 4 or 5), and control summaries were rated substantially lower (mean 2.9).
However, the separation is less pronounced than in the captioning task: 33\% of the control summaries still received a rating of 4 or 5.
We attribute this to the higher level of abstraction of this task: a summary such as \enquote{smooth downward slopes} that was shuffled to a different feature, or had a single property inverted, may still partially overlap with that feature's cluster captions.
In contrast, a mismatched caption for a single, visible time series is immediately apparent.
Inter-annotator agreement was somewhat lower than in the captioning task in chance-corrected terms~(Krippendorff's ordinal $\alpha = 0.30$); however, co-rating annotators were still within one scale point in 81\% of cases.

\section{Additional Steering Evidence}
\label{app:sec:steering_evidence}
This appendix gives construction, selection, and extended results for \Cref{sec:results:targeted_steering}.
The synthetic and Christmas studies use frozen Chronos-2 and its 3,072-feature T-SAE ($4\times$ expansion, training $k=4$), editing the output of encoder layer~3.

\subsection{Synthetic Dynamics and Selection}
\label{app:sec:steering_synthetic}

This original 2,048-pair supporting study is separate from the 6,144-pair comparison in \Cref{app:sec:steering_fresh}.
The synthetic pairs differ only by a known impulse to one latent state.
This provides an exact reference effect for evaluating the forecast changes induced by sparse edits.

\paragraph{Generator.}
The latent state $\bm q_t$ contains level, velocity, cosine, and sine coordinates, with transition and observation equations
\begin{equation}
\begin{gathered}
    \bm q_t=\bm A\bm q_{t-1}+\bm\epsilon_t,
    \qquad y_t=\bm c^\top\bm q_t+\eta_t,
    \qquad \bm c=(1,0,1,0)^\top, \\
    \bm A=\begin{pmatrix}
        0.985 & 1 & 0 & 0 \\
        0 & 0.965 & 0 & 0 \\
        0 & 0 & 0.995\cos\theta & -0.995\sin\theta \\
        0 & 0 & 0.995\sin\theta & 0.995\cos\theta
    \end{pmatrix},
    \qquad \theta=2\pi/32.
\end{gathered}
\label{eq:steering_generator}
\end{equation}
The initial coordinates are independent zero-mean Gaussians with standard deviations $(0.3,0.002,0.15,0.15)$, followed by 128 burn-in steps.
Process noise has independent Gaussian coordinates with standard deviations $(0.015,0.0005,0.006,0.006)$; observation noise is $\eta_t\sim\mathcal N(0,0.02^2)$.

Each pair shares its initial state and all noise realizations.
At index 496, the treated state receives a single impulse $\bm v_i=a_i\bm b_r$, where $\bm b_r\in\{\pm\bm e_1,\pm0.09\bm e_2,\pm\bm e_3,\pm\bm e_4\}$ and $a_i=\max(\operatorname{sd}(y^c_{i,0:511}),0.05)u_i$ with $u_i\sim\mathcal U(0.9,1.1)$.
The context covers indices 0--511 and the forecast covers 512--639.
The target effect is
\begin{equation}
    \Delta^*_{i,t}=\bm c^\top \bm A^{t-496}\bm v_i,
    \qquad t=512,\ldots,639.
    \label{eq:steering_known_effect}
\end{equation}
It is the difference between future means conditioned on the two latent states at index 511.
Linearity and shared additive noise also make it equal to the realized paired difference, up to numerical precision.
Errors use the generator's original units.

\paragraph{Intervention and Selection.}
The generator draws a new trajectory for each pair (seed 260928).
Each rule has 128 direction-training, 128 validation, and 256 test pairs; the optimizer uses seed 260930.
Training estimates the signed mean code difference at context token 31.
We retain its $K$ largest absolute coordinates and apply the decoded offset only at that token.
The inference SAE uses JumpReLU and no additional activation normalization; Chronos-2 retains its own input normalization and forecast rescaling.

The expanded search uses
\[
\begin{aligned}
    K &\in\{1,3,5,10,20,50,3072\}, \\
    \alpha &\in\{-4,-2,-1,0,0.5,1,2,3,4,6,8,12\}.
\end{aligned}
\]
Gains are either constant or scaled by the control-context standard deviation relative to its training mean.
This gives 168 candidates per rule, or 72 when $K\in\{1,3,5\}$.
Mean validation effect MAE selects the first minimizer.
All selected sparse gains are constant across test pairs (\Cref{tab:steering_sparse_supports}).
The expanded search selects $(K,\alpha)=(10,2)$ for Level~+ and Cosine~$-$, and the same settings as the sparse search for the other six rules.

\begin{figure}[H]
\centering
\includegraphics[width=\linewidth]{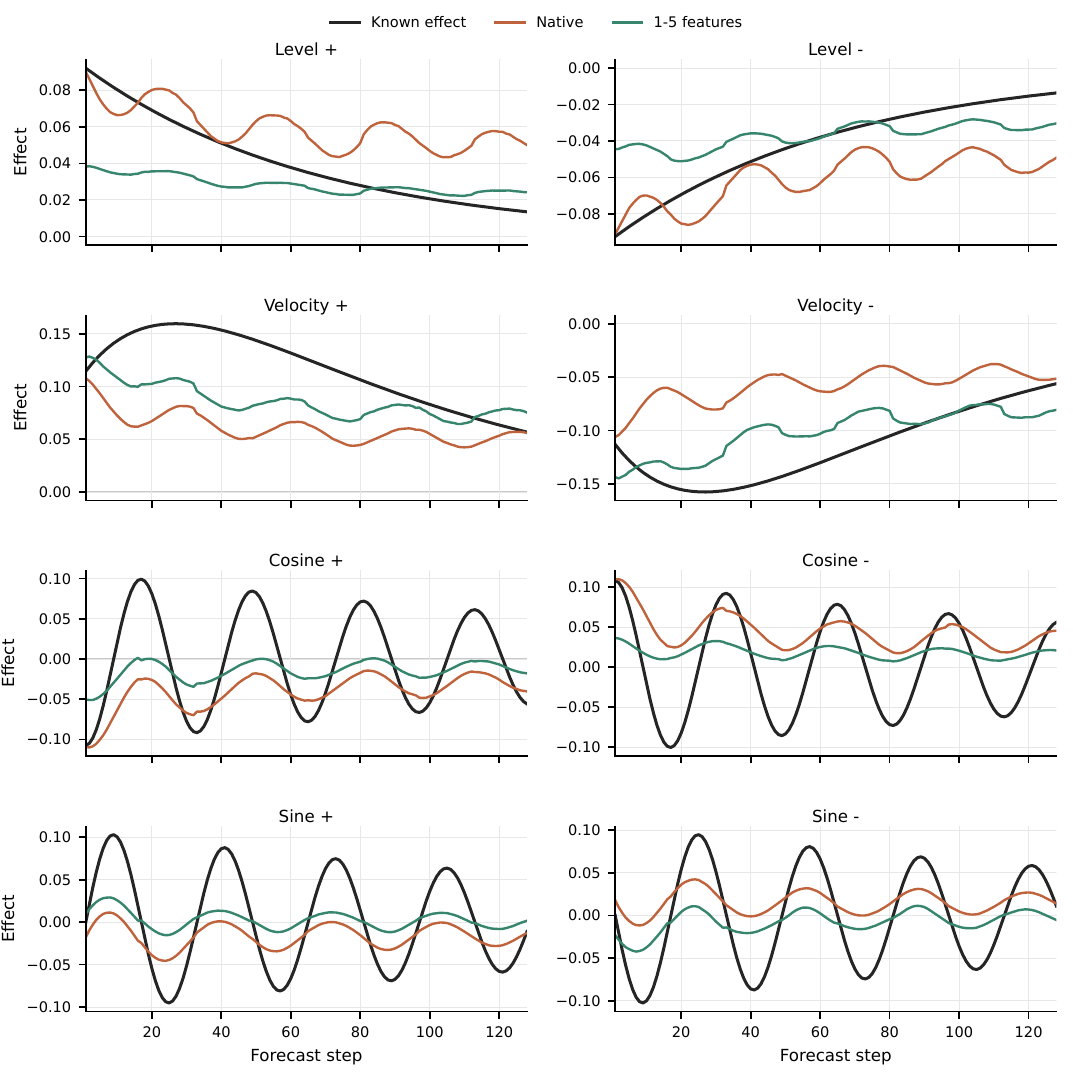}
\caption{\textbf{Forecast responses across all eight synthetic rules.}
Mean known effects and corresponding native and sparse-edit forecast changes over 256 test pairs per rule.}
\label{fig:synthetic_effect_profiles}
\end{figure}

\paragraph{Evaluation.}
We use the median of the nine forecast quantiles $0.1,\ldots,0.9$.
Effect MAE averages absolute errors over 128 steps, then pairs and rules.
Confidence intervals use 2{,}000 pair-bootstrap replicates within each rule (seed 260928), with equal rule weighting.
Forecast-level errors are reported separately in \Cref{tab:steering_forecast_errors}; full response profiles appear in \Cref{fig:synthetic_effect_profiles}.
The no-edit comparator predicts zero effect, not zero observations.
Forecast-level errors assess the treated future rather than only its change.
\begin{figure}[H]
    \centering
    \includegraphics[width=\linewidth]{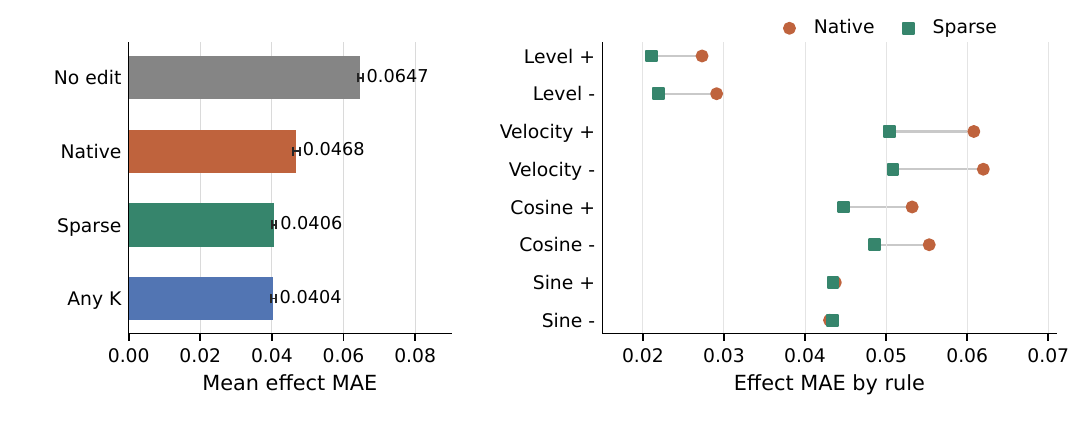}
    \caption{\textbf{Sparse steering on known dynamics.}
    Left: effect MAE over 2{,}048 test pairs with 95\% bootstrap intervals; ``Any $K$'' permits larger feature supports.
    Right: native and sparse errors by rule.}
    \label{fig:synthetic_effect_error}
\end{figure}

\begin{table}[H]
\centering
\small
\caption{\textbf{Selected synthetic interventions.}
Feature IDs are ordered by absolute training mean code difference; errors are test effect MAE.}
\label{tab:steering_sparse_supports}
\begin{tabular}{lrrlrr}
\toprule
Rule & $K$ & $\alpha$ & Feature IDs & Native & SAE \\
\midrule
Level $+$    & 5 & 2  & 2075, 631, 525, 19, 462    & 0.0273 & 0.0210 \\
Level $-$    & 3 & 4  & 525, 117, 2075             & 0.0291 & 0.0219 \\
Velocity $+$ & 3 & 12 & 631, 2075, 462             & 0.0608 & 0.0504 \\
Velocity $-$ & 5 & 12 & 2075, 525, 631, 117, 1894  & 0.0620 & 0.0509 \\
Cosine $+$   & 1 & 8  & 20                         & 0.0532 & 0.0448 \\
Cosine $-$   & 1 & 6  & 567                        & 0.0553 & 0.0486 \\
Sine $+$     & 1 & 12 & 433                        & 0.0437 & 0.0434 \\
Sine $-$     & 1 & 12 & 76                         & 0.0430 & 0.0434 \\
\bottomrule
\end{tabular}
\end{table}

\begin{table}[H]
\centering
\small
\caption{\textbf{Synthetic evaluation targets.}
MAE averaged equally over eight rules.}
\label{tab:steering_forecast_errors}
\begin{tabular}{lrrr}
\toprule
Target & Native & 1--5 features & Expanded $K$ \\
\midrule
Known effect                    & 0.0468 & 0.0406 & 0.0404 \\
Treated latent-state conditional mean & 0.0698 & 0.0651 & 0.0648 \\
Realized treated future          & 0.1055 & 0.1025 & 0.1023 \\
\bottomrule
\end{tabular}
\end{table}

\paragraph{Response Profiles.}
\Cref{fig:synthetic_effect_profiles} complements the aggregate MAE results by showing the mean forecast responses for all eight intervention rules.
Sparse edits track the known effects more closely than the native forecast changes, especially for the level, velocity, and cosine rules.
For the seasonal rules, the edits still move the forecast in the intended direction, but the response remains attenuated relative to the reference effect.

\clearpage

\subsection{Comparison of Steering Directions}
\label{app:sec:steering_fresh}

We extend the generator in \Cref{app:sec:steering_synthetic} with three dataset draws, each containing 256 test pairs for each of the eight signed rules.
The resulting 6{,}144 pairs are shared by all methods within each evaluation.
The Chronos-2 and SAE checkpoints remain fixed.
Directions are fitted on separate training data, and each method selects its own gain on validation data.
Ranked methods also select $K\in\{1,3,5\}$.
The independent setting fits each signed rule separately.
Balanced reversal fits a direction from the positive training rule and selects its gain using both validation signs, then applies that direction with opposite signs at test time.

The native response is the difference between forecasts of the treated and control inputs; the zero-effect reference uses the unedited control forecast.
Random decoder and isotropic controls average the losses of ten draws, each with its own validation-selected gain.
Effect MAE averages over the 128-step horizon, pairs, and rules.
Pointwise 95\% intervals use 4{,}000 paired bootstrap resamples within dataset-by-signed-rule strata, with the checkpoints and selected gains and supports held fixed.

The initial gain grid extends to 4.
An expanded validation search extended gains through 32, conditionally to 64 and 128, and, after inspecting validation responses, to 256, 512, and 1024 for triggered velocity groups.
Each method and random draw uses its own selected gain; ranked families search three support sizes, so total family search counts differ.
The same held-out pairs are used for both selections.
Bootstrap intervals condition on the fitted checkpoint, directions, selections, and random draws.

\begin{table}[h]
    \centering
    \caption{Effect MAE for all methods using expanded validation-selected gains; ranked families also select $K$.}
    \begin{tabular}{lrr}
        \toprule
        Method & Independent & Reversal \\
        \midrule
        No edit ($\Delta=0$) & 0.0656 & 0.0656 \\
        Native input response & 0.0473 & 0.0473 \\
        SAE & 0.0419 & 0.0435 \\
        PCA variance & 0.0451 & 0.0472 \\
        PCA contrast & 0.0443 & 0.0459 \\
        Raw hidden & 0.0427 & 0.0450 \\
        Residual & 0.0468 & 0.0507 \\
        Full SAE & 0.0433 & 0.0453 \\
        Random decoder (10) & 0.0581 & 0.0595 \\
        Isotropic (10) & 0.0650 & 0.0652 \\
        \bottomrule
    \end{tabular}
\end{table}

\begin{figure}[p]
    \centering
    \includegraphics[width=0.78\linewidth]
        {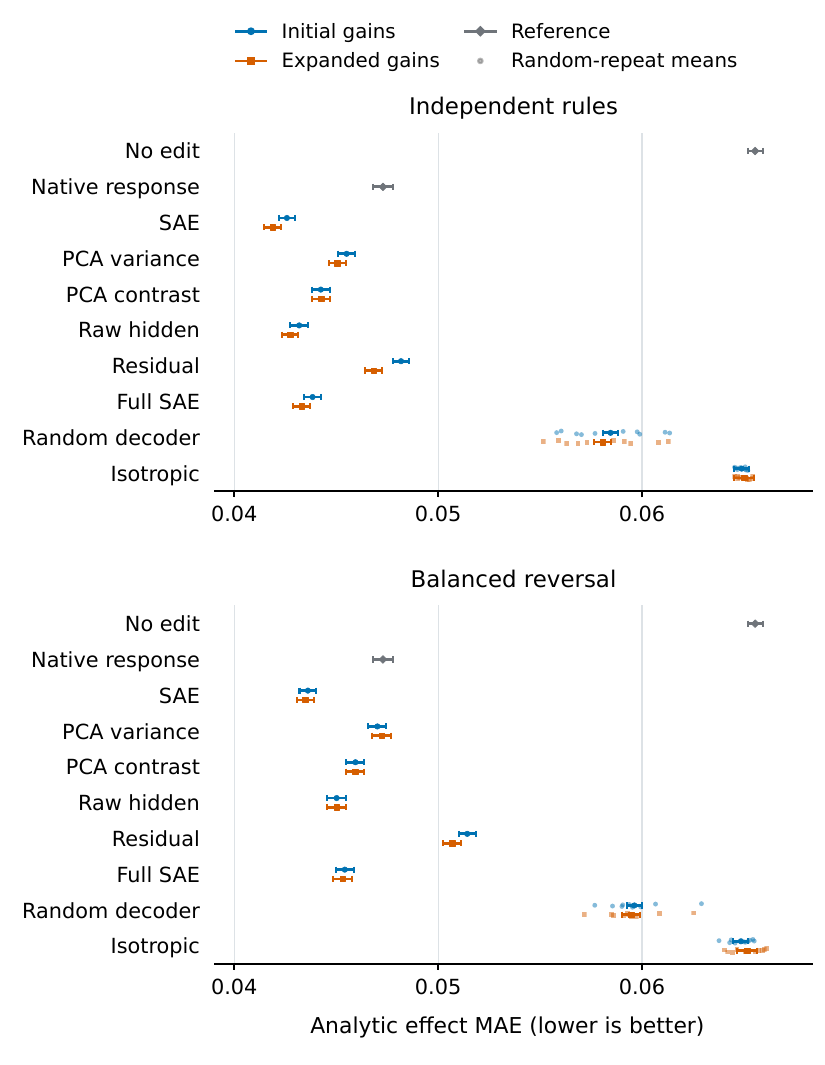}    \caption{\textbf{Performance under two validation grids.}
        Initial and expanded validation-selected gains on the same 6{,}144 held-out pairs per setting.
        Bars show 95\% paired bootstrap intervals with checkpoints and directions fixed; small dots show ten random-repeat means.}
    \label{fig:synthetic_policy_comparison}
\end{figure}

\paragraph{Selection and Gain Sensitivity.}
\Cref{fig:synthetic_policy_comparison} compares the initial and expanded validation grids for this method comparison on the same held-out test pairs.
Expanded selection changes SAE effect MAE from 0.0426 to 0.0419 for independently fitted rules and from 0.0436 to 0.0435 for balanced reversal.
The paired expanded-minus-initial 95\% intervals are $[-0.0009,-0.0004]$ and $[-0.0003,0.0000]$, respectively.
The independent negative-velocity error decreases by 13.4\%, while positive-velocity error increases by 3.4\%.
\Cref{fig:synthetic_gain_sensitivity} shows the distinct gain responses underlying these changes.
All gains and supports are selected before evaluating the held-out test pairs.

\begin{figure}[p]
    \centering
    \includegraphics[page=1,width=0.63\linewidth]
        {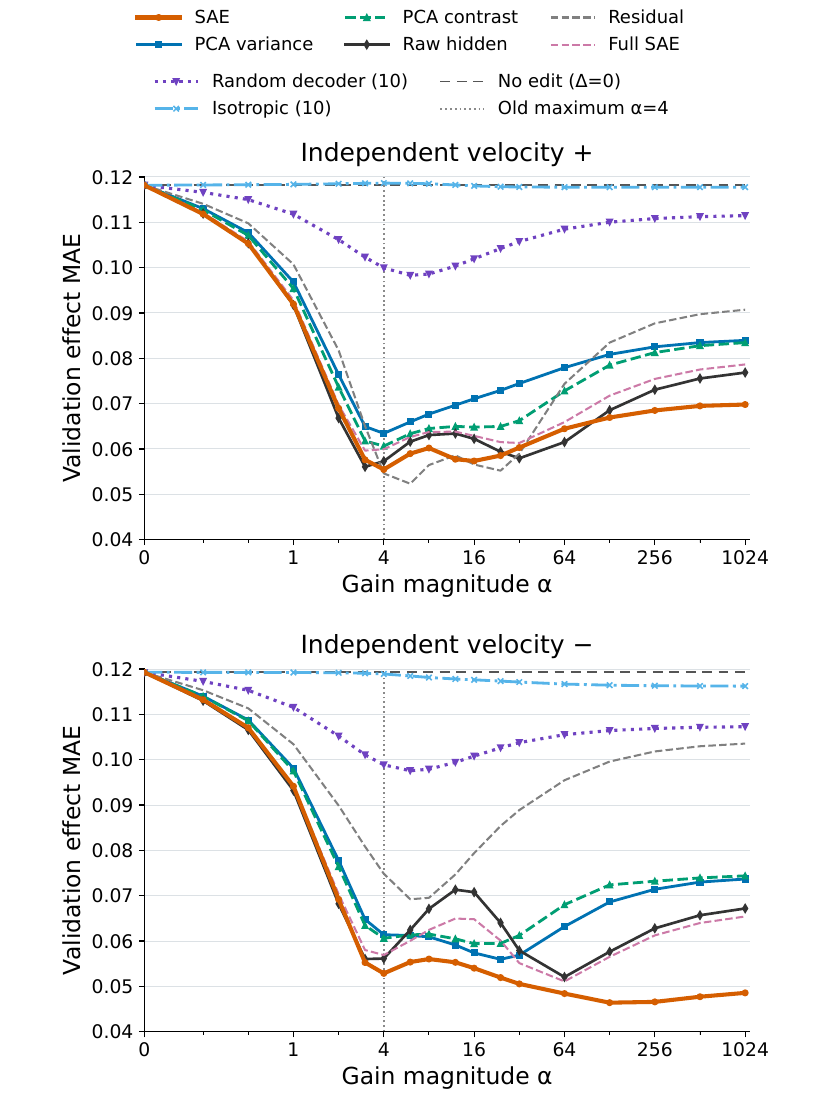}
    \caption{\textbf{Gain sensitivity for velocity interventions.}
    Validation effect MAE for positive velocity (top) and negative velocity (bottom).
    Curves average three direction fits.
    At each gain, ranked methods select their support size; random controls average ten draws.
    The dotted line marks the initial comparison grid's maximum gain, $\alpha=4$.
    Final gains are selected separately for each method and fit.}
    \label{fig:synthetic_gain_sensitivity}
\end{figure}

\begin{figure}[p]
    \ContinuedFloat
    \centering
    \includegraphics[page=2,width=0.63\linewidth]
        {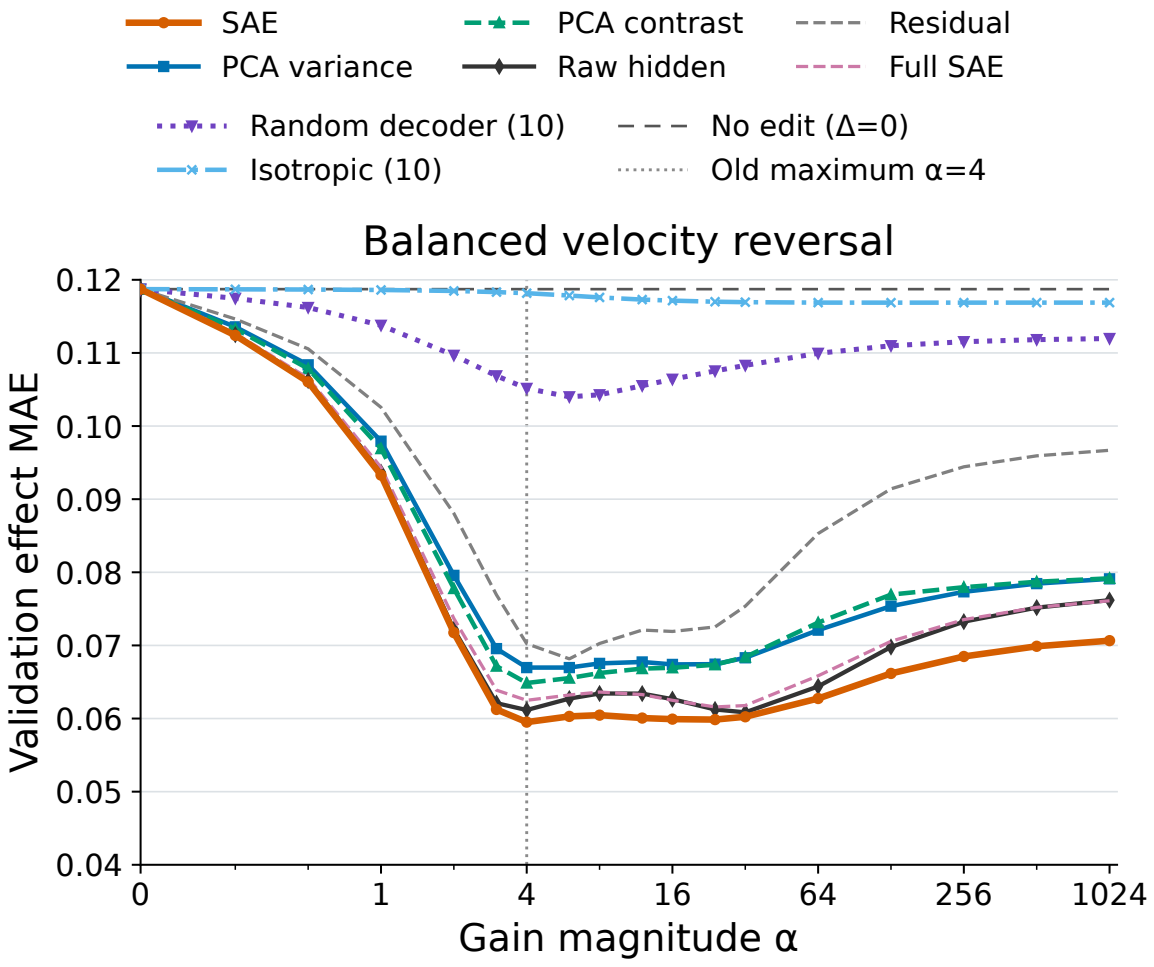}
    \caption{\textbf{Gain sensitivity for balanced velocity reversal.}
    The continuation uses a shared direction for both velocity signs, with the same validation averaging and controls.}
\end{figure}

\paragraph{SAE training seeds.}
We additionally evaluate three independently trained Chronos-2 SAEs (seeds 42, 43, and 44) on the same original 2{,}048 held-out pairs, using validation-selected edits.
Independent-rule effect MAEs are 0.0427, 0.0421, and 0.0418; balanced-reversal errors are 0.0444, 0.0445, and 0.0457, respectively.

\FloatBarrier

\subsection{Electricity Protocol and Diagnostics}
\label{app:sec:steering_electricity}

In this case study, we use historical Christmas patterns to select a single-feature edit for a forecast issued on Christmas Eve.
We compare the resulting forecasts with native Chronos-2 and a calendar-based historical-ratio baseline.

\paragraph{Data and Discovery.}
We use the hourly GIFT-Eval electricity/H data derived from UCI ElectricityLoadDiagrams20112014, without further resampling.
For 2011--12, discovery compares each meter's 512-hour histories ending December~25 and December~18 at 23:00.
The mean final-token code difference $\overline{\Delta\bm h}$ ranks features by absolute magnitude; the top 16 enter selection.
\Cref{fig:christmas_feature_discovery} displays the top eight.

For candidate $j$, let $\bm r_j=D(\overline{\Delta h}_j\bm e_j)-D(\bm 0)$.
Each candidate is rescaled to the norm of the first-ranked direction, feature~525:
\begin{equation}
    \bm d_j=\frac{\|\bm r_{525}\|_2}{\|\bm r_j\|_2}\bm r_j.
    \label{eq:christmas_direction_scale}
\end{equation}
This gives equal per-token edit norms across candidates at a common gain.
The selected edit adds $8\bm d_{2735}$ at context positions 24--31, regardless of the feature's original activation.
Register and future-patch states are unchanged at the intervention layer.

\paragraph{Selection and Evaluation.}
Selection compares 16 features, gains $\alpha\in\{\pm2,\pm4,\pm8,\pm16,\pm32\}$, and widths 1 or 8 (320 configurations).
The 343 valid 2013 meters are split by the parity of the first SHA-256 byte of their IDs: 166 for selection and 177 for a separate evaluation.
Feature~2735, gain~8, and width~8 minimize selection nMAE.
Native/edit/ratio scores are 0.260/0.158/0.216 on the selection split and 0.253/0.145/0.194 on the remaining meters.

Eligible windows have finite observations and context/reference means above 5.
Two meters with nonfinite native forecasts are excluded in each year, leaving 366 in 2014, including all 343 from 2013.
The input ends December~24 at 23:00; the target is December~25, 00:00--23:00.
For context mean $a_m$ and 24-hour target $y_{m,t}$, we report
\begin{equation}
    a_m=\frac{1}{512}\sum_{u=1}^{512}s_{m,u},
    \qquad
    \mathrm{nMAE}=\frac{1}{366}\sum_{m=1}^{366}
    \frac{1}{24a_m}\sum_{t=1}^{24}|\hat y_{m,t}-y_{m,t}|.
    \label{eq:steering_christmas_metric}
\end{equation}
Errors are computed per meter, not from the plotted mean profile.
The edit improves 303 meters over native and 264 over historical ratio.
A 2{,}000-replicate meter bootstrap (seed 251225) gives an edit-minus-native interval of $[-0.1482,-0.1157]$.

\begin{table}[h]
    \centering
    \caption{\textbf{Christmas forecast performance.}
    Results across 366 meters.}
    \label{tab:christmas_diagnostics}
    \begin{tabular}{lrrr}
    \toprule
    Metric & Native & SAE edit & Historical ratio \\
    \midrule
    Mean nMAE             & 0.3233 & 0.1913 & 0.2435 \\
    Median per-meter nMAE & 0.2463 & 0.1262 & 0.1760 \\
    \bottomrule
    \end{tabular}
\end{table}

\paragraph{Historical-Ratio Baseline.}
The plotted historical-ratio baseline multiplies the observed December~18, 2014 hourly profile by
\begin{equation}
    R_m=\operatorname{median}_{y\in\{2011,2012\}}
    \operatorname{clip}_{[0.2,2]}
    \left(\frac{\overline y_{m,y,\mathrm{Dec}\,25}}
                     {\overline y_{m,y,\mathrm{Dec}\,18}}\right),
    \label{eq:steering_historical_ratio}
\end{equation}
where bars denote daily means and only valid historical ratios are used.
Of 366 meters, 328 have their own ratio; the remaining 38 use the pooled median 0.6134.

\paragraph{Feature and Gain Diagnostics.}
Feature~2735 survives 275 of 298 hop-2 perturbations and 278 of 298 hop-3 perturbations (critical count 277; null survival probability 0.9; significance 0.05).
It activates in 34 of 366 unedited contexts and in the final eight positions for 11.
A gain-sensitivity sweep shows stable performance around the selected gain $\alpha=8$.

\begingroup
\setlength{\intextsep}{6pt}
\begin{figure}[H]
\centering
\includegraphics[width=0.5\linewidth]{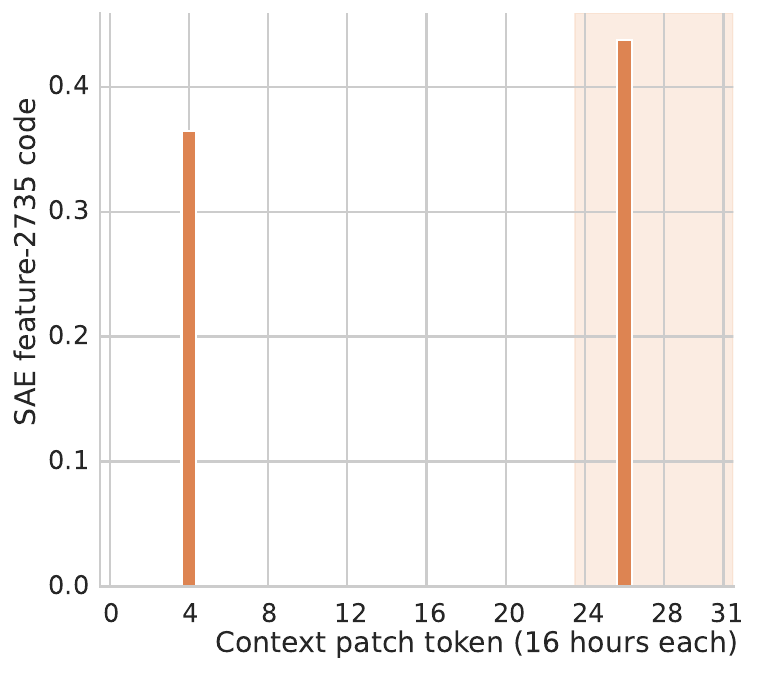}
\caption{\textbf{Feature 2735 across the observed context.}
SAE codes over the 32 context-patch states of meter MT\_134.
Shading marks the final eight states used in the steering example.}
\label{fig:feature2735_context_codes}
\end{figure}

\begin{figure}[H]
\centering
\includegraphics[width=0.8\linewidth]{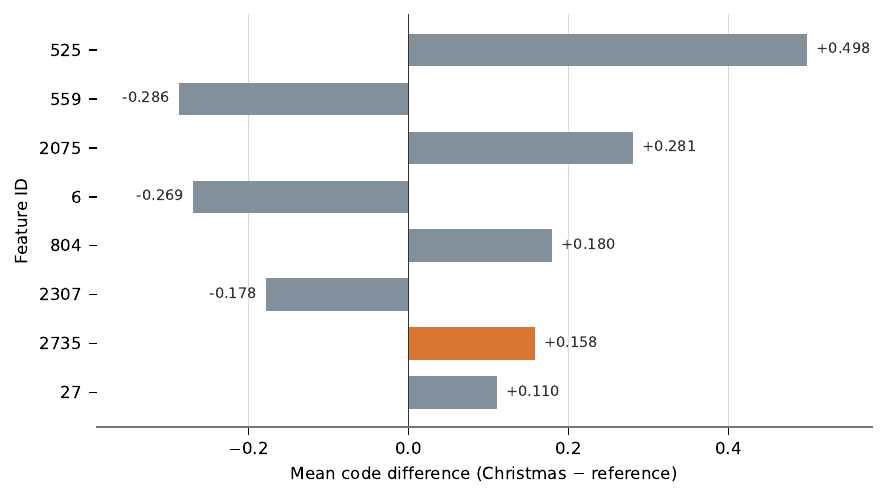}
\caption{\textbf{Historical feature discovery.}
Top eight SAE features with the strongest Christmas/reference activation shifts in 2011--12.
Feature~2735, later selected for steering, is highlighted.}
\label{fig:christmas_feature_discovery}
\end{figure}

\begin{figure}[H]
\centering
\includegraphics[width=0.8\linewidth]{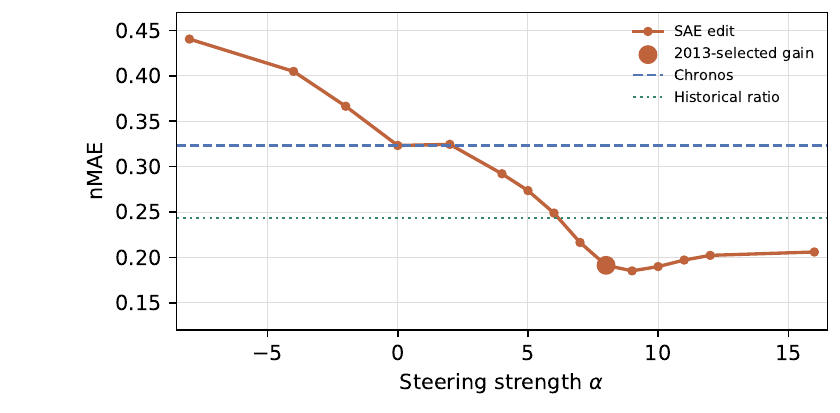}
\caption{\textbf{Gain sensitivity on 2014.}
The marker denotes the 2013-selected gain $\alpha=8$.}
\label{fig:christmas_alpha_sensitivity}
\end{figure}

\begin{figure}[H]
\centering
\includegraphics[width=0.85\linewidth]{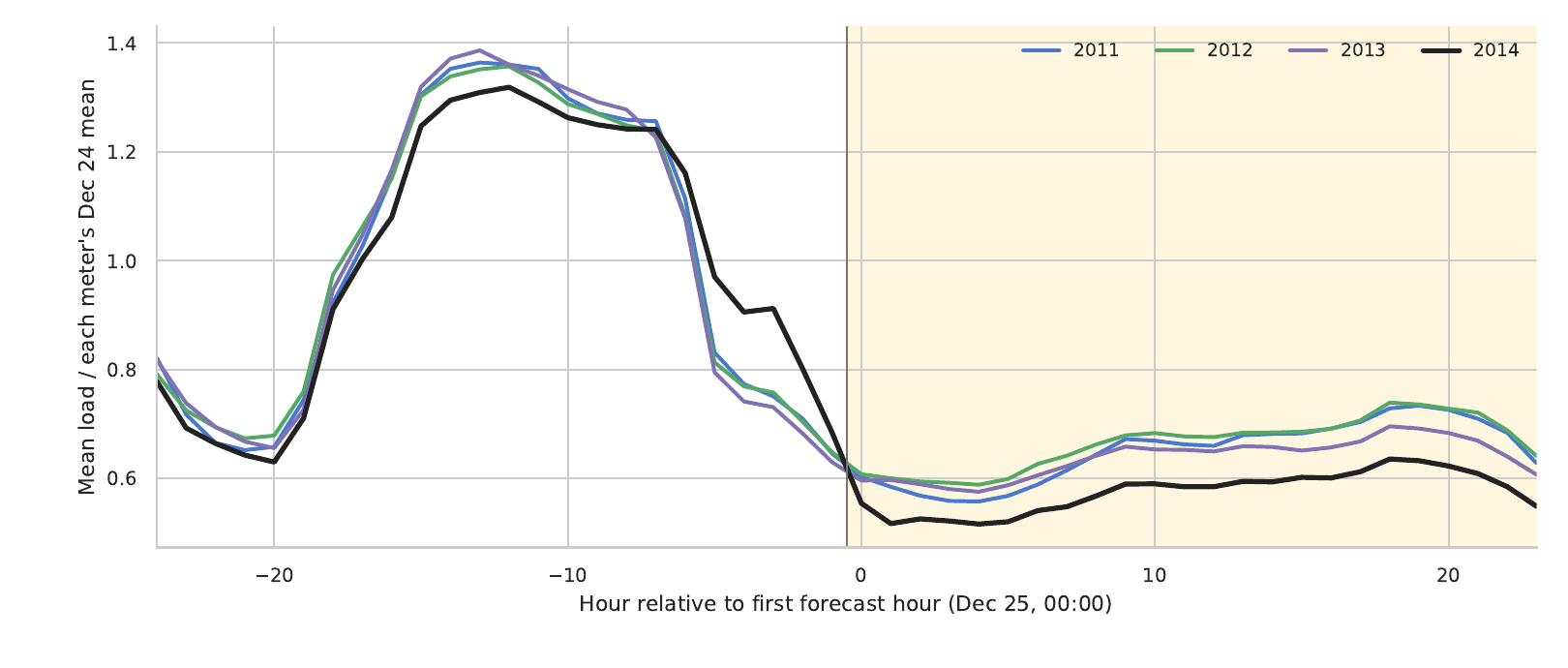}
\caption{\textbf{Observed Christmas profiles, 2011--14.}
Mean load over 158 common meters, normalized by each meter-year's December~24 mean.
Shading marks December~25.}
\label{fig:christmas_history}
\end{figure}
\endgroup

\FloatBarrier

\subsection{Bidirectional Edits of a Real Forecast}
\label{app:sec:steering_west}

We use a retrospectively selected ERCOT WEST window to examine how reversing the same sparse edit changes a real load forecast.
The 48-hour forecast begins on February~15, 2021 at 08:00 in the dataset's timestamps.
Feature budgets and gains are selected for this example.
Chronos-2 uses feature~214, and TimesFM-3 uses features 897, 22, and 4468.
Directions decode the mean current-minus-prior SAE-code contrast across eight regions.
This construction uses current and prior histories spanning 680 hours; the native forecast receives the current 512-hour history.

\begin{figure}[p]
    \centering
    \includegraphics[width=0.55\linewidth]
        {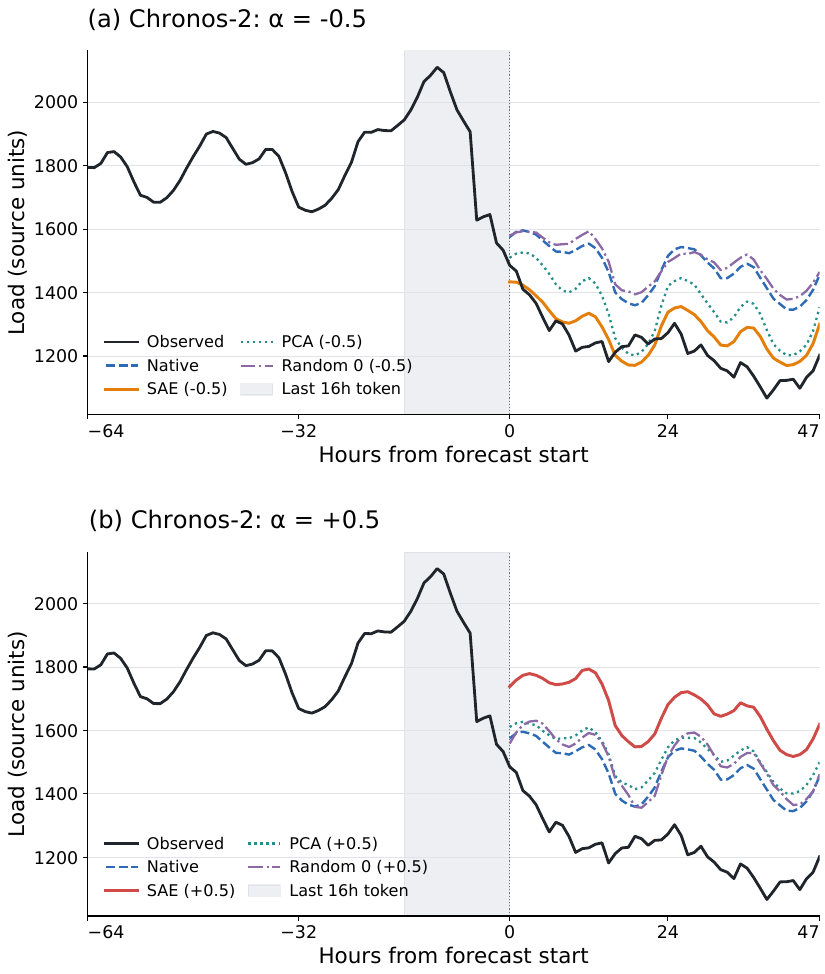}
    \caption{\textbf{Bidirectional steering of a Chronos-2 load forecast.}
    Median forecasts for the selected ERCOT WEST window using one SAE feature.
    The two panels apply gains $\alpha=-0.5$ (top) and $\alpha=+0.5$ (bottom) to the same direction.
    SAE, PCA-variance, and fixed random-decoder edits are compared with the native forecast on the same 48-hour future.
    Shading marks the edited final 16-hour context token.}
    \label{fig:west_bidirectional_chronos}
\end{figure}

\begin{figure}[p]
    \centering
    \includegraphics[width=0.55\linewidth]
        {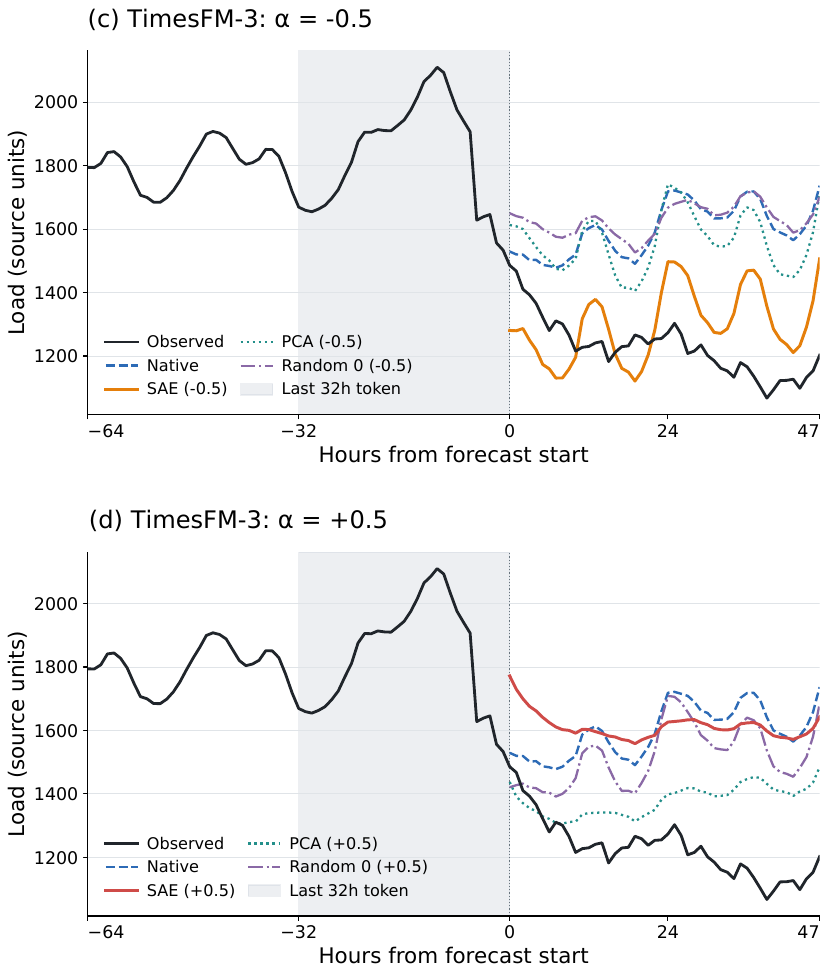}
    \caption{\textbf{Bidirectional steering of a TimesFM-3 load forecast.}
    Median forecasts for the same ERCOT WEST window as \Cref{fig:west_bidirectional_chronos}, using three SAE features.
    Gains $\alpha=-0.5$ (top) and $\alpha=+0.5$ (bottom) reverse each method's displacement.
    Shading marks the edited final 32-hour context token.
    All methods share the observed input and 48-hour forecast target.}
    \label{fig:west_bidirectional_timesfm}
\end{figure}

Each method applies the same displacement with gains $\alpha=-0.5$ and $\alpha=+0.5$ at the final observed token, spanning 16 hours in Chronos-2 and 32 hours in TimesFM-3.
Within each model, PCA-variance and fixed random-decoder controls match the SAE edit norm.
The hidden-state norms are 1.1721 for Chronos-2 and 32.8803 for TimesFM-3.
For Chronos-2, native, negative-gain, and positive-gain SAE forecasts have full-horizon MAE 246.97, 70.76, and 439.30, respectively; the corresponding TimesFM-3 values are 369.83, 153.38, and 385.36.
\Cref{fig:west_bidirectional_chronos,fig:west_bidirectional_timesfm} show the forecast trajectories for both signs and all plotted controls.

\begin{figure}[p]
    \centering
    \includegraphics[width=0.55\linewidth]
        {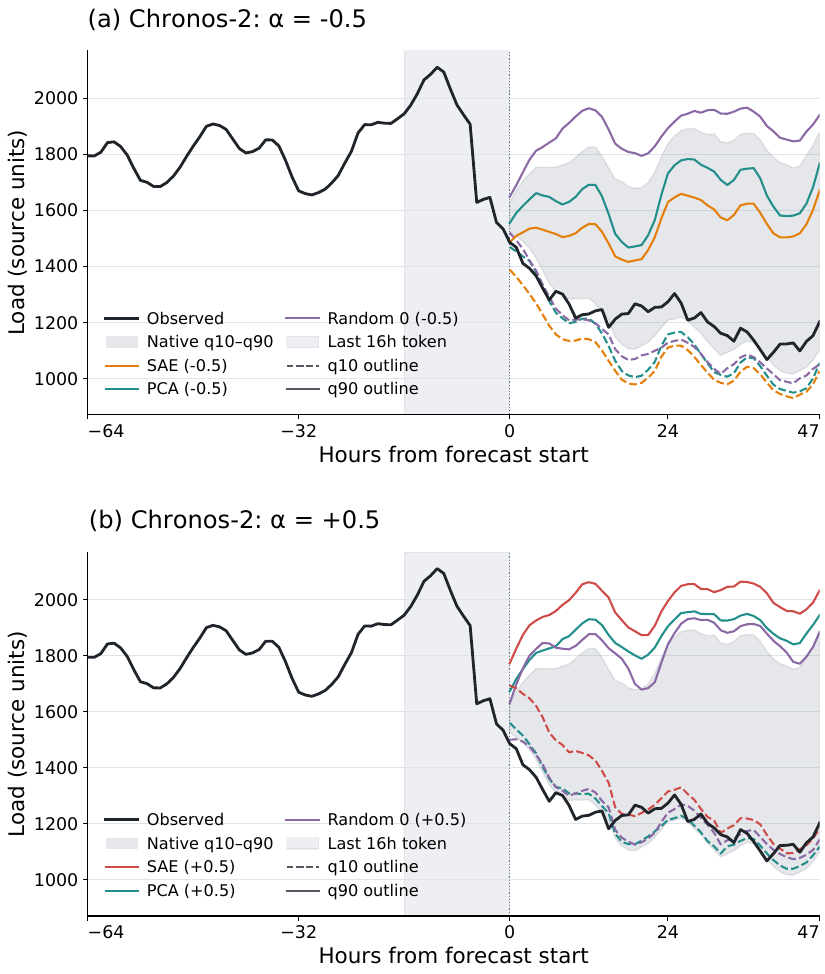}
    \caption{\textbf{Chronos-2 forecast quantiles under signed edits.}
    Predictive intervals for the example in \Cref{fig:west_bidirectional_chronos}, with gains $-0.5$ (top) and $+0.5$ (bottom).
    Gray bands show the native 10th--90th percentile interval; colored dashed and solid lines show the edited 10th and 90th percentiles, respectively.
    Shading marks the final observed context token.}
    \label{fig:west_quantiles_chronos}
\end{figure}

\begin{figure}[p]
    \centering
    \includegraphics[width=0.55\linewidth]
        {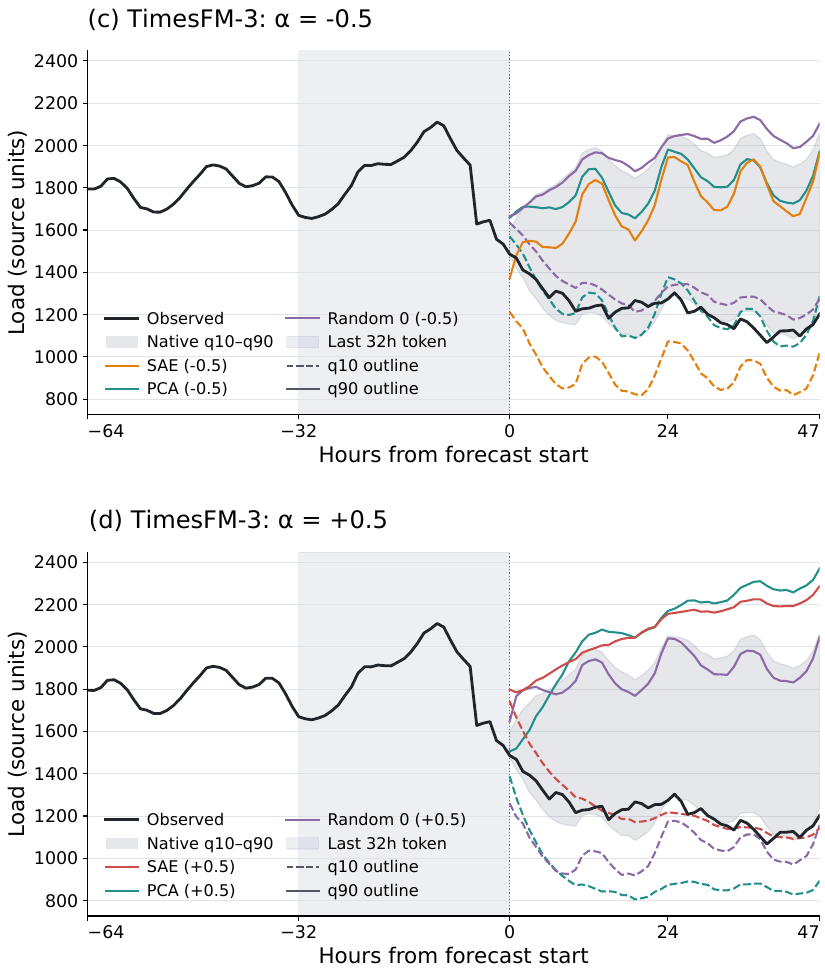}
    \caption{\textbf{TimesFM-3 forecast quantiles under signed edits.}
    Predictive intervals for the example in \Cref{fig:west_bidirectional_timesfm}, with gains $-0.5$ (top) and $+0.5$ (bottom).
    Gray bands show the native 10th--90th percentile interval; colored dashed and solid lines show the edited 10th and 90th percentiles, respectively.
    Shading marks the final observed context token.}
    \label{fig:west_quantiles_timesfm}
\end{figure}

The predictive intervals respond differently across models.
At gain $-0.5$, the SAE edit narrows Chronos-2's mean 10th--90th percentile width by 21.1\% and widens TimesFM-3's by 8.2\% (\Cref{fig:west_quantiles_chronos,fig:west_quantiles_timesfm}).
Chronos-2's 5th-percentile pinball loss and TimesFM-3's 10th-percentile pinball loss increase; TimesFM-3's MAE also increases over the first six forecast hours.
These distributional and horizon-specific responses accompany the reductions in full-horizon median error.

\clearpage

\section{Empirical Comparison to Related Work}
\label{app:sec:comparing_to_mishra}

To directly compare with \citet{mishra2026dissecting}, we compare the properties of the SAE described in that work with those employed as part of Zeitgeist.
\citet{mishra2026dissecting} considers only the point-wise Chronos-T5-Large model, whereas Zeitgeist was developed for the now prevalent patch-wise models.
We adapted the SAE training to work with Chronos-T5-Large.
Since measuring geometricity at a single time step is not helpful for interpretability, we focus on detecting locality across their and our SAEs.

\paragraph{Reproduction of Experiments.}
Since \citet{mishra2026dissecting} provides neither an implementation, the concrete set of synthetic concept samples, nor a checkpoint of the trained SAE, we reproduced the experiments using only the details in the paper.
For \citet{mishra2026dissecting}, we trained SAEs with $8\times$ expansion, $k{=}64$, and 50k training steps.
Unlike their plain TopK, we use BatchTopK for consistency with the rest of this work.
We compared it to our configuration, which uses BatchTopK, $4\times$ expansion, and $k{=}4$.
The targeted early/mid/late layers are layers 6/12/24 of the Chronos-T5-Large encoder and layers 3/7/11 of Chronos-2.
Since Chronos-T5 is more limited in context length, it only reads the last 512 samples of each series, while Chronos-2 reads all 1{,}024.
We train on the same KernelSynth and GIFT-Eval pretraining mix as the rest of this work.
However, since the point-wise Chronos-T5 model produces substantially more tokens, we followed \citet[App.~B]{mishra2026dissecting} by fitting the SAEs on an unbiased subset of $\sim$100k time series.

\paragraph{Reproduction of the Feature Taxonomy.}
For a direct comparison of the fraction of detected synthetic features in the taxonomy of \citet{mishra2026dissecting}, we reconstruct the set of concepts from the ten provided category names.
In \Cref{app:sec:synthetic_shapes_dataset}, we used a randomized background process and only edited specific patches to include the corresponding concepts.
In contrast, we reproduce \citet{mishra2026dissecting} by rendering each category as a property of the whole length of the series on top of the background process from \Cref{app:sec:synthetic_shapes_dataset}.
Again, we generate 512 series per category (i.e., 5{,}120 in total), each 1{,}024 time steps long.
We generated the following features:
\setlist[description]{font=\normalfont\itshape, labelindent=0.5cm}
\begin{description}
    \item[Trend] upward and downward are linear ramps of total height 1--3 across the series.
    \item[Seasonality] is a sine of period 16--64.
    \item[Frequency] high and low are sines of period 3--8 and 128--256 samples, respectively.
    We set the amplitude between 0.25--0.8 and randomize the phase.
    \item[Level shift] up and down are steps of height 0.35--1.0, placed 64--448 samples from the end.
    \item[Noise] adds white noise with standard deviation 0.05--0.1.
    \item[High volatility] adds white noise whose standard deviation ramps from 0 to 0.2--0.4 over the series.
    \item[Low volatility] removes the background noise, leaving the random walk plus jitter of standard deviation 0.005.
\end{description}
All mentioned ranges are sampled uniformly and independently per series.
The background process is sampled anew for each individual sample.

\paragraph{Calibration for Direct Comparison.}
A latent $j$'s correlation $r_j$ is computed between its maximum activation along each series and the overall category indicators, i.e.:
\[
    r_j = \max_{p \in \{1,\dots,P\}, \  c \in \{1,\dots,10\}} \operatorname{corr}(h_{p,j}^c, I_{c}) ,
\]
where $\operatorname{corr}$ denotes the Pearson correlation coefficient.
\citet{mishra2026dissecting} counts $j$ as having identified one of the ten categories if $r_j \geq r^\ast$ for some undisclosed threshold $r^\ast$.
We calibrate $r^\ast = 0.375$ so that their configuration reproduces the early-layer share from their reported Tab.~2, i.e., an overall detection rate of 4.9\% across latents.
On the now point-wise Chronos-T5, our sparser configurations use only 3--8\% of the SAE latents.
Therefore, we additionally provide results normalized not by the number of all latents, but by the latents that fire at least once on the SAE's probing corpus, i.e., those that are relevant for the feature taxonomy.

\paragraph{Results.}
The results for concept detection summarized in \Cref{tab:mishra_matched} show that Zeitgeist learns more specific and relevant representations overall.
\Cref{tab:mishra_zeitgeist} compares the representations of the reproduced SAE on our diverse corpus of probing time series~(KernelSynth and GIFT-Eval, see \Cref{sec:exp}).

\newpage
\begin{table}[H]
  \centering
  \caption{\textbf{Direct comparison of \citet[Tab.~2]{mishra2026dissecting} with our work, Zeitgeist.}
    This shows that on Chronos-T5-Large, Zeitgeist learns more specific representations (e.g., 0.7\% < 4.9\%), and if the latent feature was ever activated on the corpus, it is much more likely to also be relevant for some concept (e.g., $22.7\% > 6.0\%$).
    The comparison on the patch-wise Chronos-2 model is provided for reference and shows that T-SAE yields more specific and relevant latent activations than BatchTopK.}
  \label{tab:mishra_matched}
  \setlength{\tabcolsep}{5.5pt}
  \begin{tabular}{lllcccccc}
    \toprule
    & & & \multicolumn{3}{c}{All latents (\%)} & \multicolumn{3}{c}{Firing latents (\%)} \\
    \cmidrule(lr){4-6} \cmidrule(lr){7-9}
    Model & SAE & Configuration & Early & Mid & Late & Early & Mid & Late \\
    \midrule
    Chronos-T5-Large & BatchTopK & \citet{mishra2026dissecting} & 4.9 & 25.8 & 59.8 & -- & -- & -- \\
    Chronos-T5-Large & BatchTopK & reproduced & 4.9 & 8.4 & 11.0 & 6.0 & 8.7 & 11.3 \\
    Chronos-T5-Large & T-SAE & ours & 0.7 & 1.8 & 1.5 & 22.7 & 22.1 & 29.2 \\
    \cmidrule(lr){1-8}
    Chronos-2    & BatchTopK & ours & 6.2 & 17.1 & 13.6 & 16.1 & 17.1 & 13.6 \\
    Chronos-2    & T-SAE & ours & 8.7 & 9.3 & 6.5 & 19.1 & 17.2 & 12.8 \\
    \bottomrule
  \end{tabular}
\end{table}

\begin{table}[H]
  \centering
  \caption{\textbf{Zeitgeist trades some reconstruction error for a much more interpretable, since more local, representation.}
    The geometricity is undefined (--) for Chronos-T5-Large, which tokenizes single time steps.}
  \label{tab:mishra_zeitgeist}
  \addtolength{\tabcolsep}{-0.16pt}
  \begin{tabular}{lccccccccc}
    \toprule
    & \multicolumn{3}{c}{\shortstack{BatchTopK (reproduced)\\Chronos-T5-Large}}
    & \multicolumn{3}{c}{\shortstack{T-SAE (ours)\\Chronos-T5-Large}}
    & \multicolumn{3}{c}{\shortstack{T-SAE (ours)\\Chronos-2}} \\
    \cmidrule(lr){2-4} \cmidrule(lr){5-7} \cmidrule(lr){8-10}
    Metric & Early & Mid & Late & Early & Mid & Late & Early & Mid & Late \\
    \midrule
    FVU ($\downarrow$)  & 0.003 & 0.010 & 0.012 & 0.125 & 0.172 & 0.114 & 0.269 & 0.430 & 0.402 \\
    Hop-0 local (\%)    & 15.7 & 10.9 & 3.5  & 62.5 & 48.6 & 8.2  & 36.3 & 23.6 & 10.5 \\
    Mono-geom.\ (\%)    & --   & --   & --   & --   & --   & --   & 47.8 & 34.6 & 36.5 \\
    Duo-geom.\ (\%)     & --   & --   & --   & --   & --   & --   & 14.9 & 24.6 & 22.6 \\
    \bottomrule
  \end{tabular}
\end{table}

\end{document}